\documentclass[letterpaper]{article} % DO NOT CHANGE THIS
\usepackage{aaai2027}  % DO NOT CHANGE THIS. The file name is aaai2027, not aaai27.
\usepackage[hyphens]{url}
\usepackage{graphicx}
\usepackage{array}
\usepackage{booktabs}
\usepackage{amsmath}
\usepackage{tikz}
\usetikzlibrary{arrows.meta, positioning, fit, backgrounds, calc}
\definecolor{craftblue}{HTML}{1F4E79}
\definecolor{craftorange}{HTML}{B44E0C}
\usepackage{natbib}
\usepackage{caption}
\title{Scaling Fleet-Wide Network Configuration Review\\ with a Deployed Multi-Agent LLM Rule-Authoring System}

\author{
    Yao~Zhang\corresponding,
    Hugo~Tinoco,
    Said~van~de~Klundert,\\
    Nikita~Rozanov,
    Hussein~Salame,
    Nandu~Kushalnagar
}
\affiliations{
    Amazon\\
    yaozhanq@amazon.com
}

\newcommand{\EnPairs}{81}          % reviews with both arms
\newcommand{\EnAgents}{162}         % agents that returned a valid record

\newcommand{\EaucA}{0.538}
\newcommand{\EaucAlo}{0.402}
\newcommand{\EaucAhi}{0.672}
\newcommand{\EaucApval}{0.591}

\newcommand{\EaucB}{0.607}
\newcommand{\EaucBlo}{0.471}
\newcommand{\EaucBhi}{0.735}
\newcommand{\EaucBpval}{0.124}

\newcommand{\EceilNum}{0}
\newcommand{\EceilDen}{81}

\newcommand{\ErhoA}{+0.420}            % spearman(risk, blocker count), arm A
\newcommand{\ErhoB}{+0.527}            % same, arm B

\newcommand{\ErhoGapLo}{-0.044}
\newcommand{\ErhoGapHi}{+0.263}

\newcommand{\EriskMeanA}{65.6}
\newcommand{\EriskMeanB}{65.6}
\newcommand{\EriskDiff}{+0.0}
\newcommand{\EsignP}{0.91}
\newcommand{\EyesPrecPct}{33}

\newcommand{\EapproveN}{2}        % how often the reviewer approved

\newcommand{\EsensA}{0.88}
\newcommand{\EspecA}{0.20}
\newcommand{\EsensB}{0.92}
\newcommand{\EspecB}{0.21}
\newcommand{\EyesN}{67}            % reviews the reviewer says a human will ask on
\newcommand{\EbaseRate}{31}        % percent of the corpus that actually carries a request
\newcommand{\EnoN}{14}      % arm A reviews the reviewer declines to flag
\newcommand{\EnoCleanN}{11} % of those, how many no human asked a change on
\newcommand{\EnoFisherP}{0.53}

\newcommand{\EbarNum}{17}

\newcommand{\EceilRiskNum}{7}
\newcommand{\EceilRiskPctB}{12.3}
\newcommand{\EceilRiskNumB}{10}

\newcommand{\EceilContA}{1}
\newcommand{\EceilContB}{2}
\newcommand{\EceilSixCiHiB}{18.5}
\newcommand{\EordAucA}{0.567}
\newcommand{\EordAucB}{0.600}
\newcommand{\EceilRiskCiLoA}{3.7}
\newcommand{\EceilRiskCiLoB}{6.2}
\newcommand{\EceilRiskCiHiA}{54.3}
\newcommand{\EceilRiskCiHiB}{34.6}

\newcommand{\EceilSixLoo}{20}       % ordinal ceiling after removing the one review that holds it down
\newcommand{\EceilSixLooDen}{80}
\newcommand{\EceilSixLooB}{13}      % checklist arm, same leave-one-out
\newcommand{\EspreadSd}{13.7}
\newcommand{\EspreadTen}{41}

\newcommand{\EspreadRange}{7}       % points between the highest and lowest class median, arm A

\newcommand{\EreqRestA}{0.610, interval [0.421, 0.783], permutation $p$ = 0.3}
\newcommand{\EreqRestB}{0.532, interval [0.329, 0.737], permutation $p$ = 0.76}
\newcommand{\EordCleanRestA}{0.567, interval [0.446, 0.687], permutation $p$ = 0.3}
\newcommand{\EordCleanRestB}{0.600, interval [0.483, 0.716], permutation $p$ = 0.12}

\newcommand{\EcalibA}{0.00 at 20 to 29 ($n$=1), 0.43 at 30 to 39 ($n$=7), 0.00 at 40 to 49 ($n$=6), 0.25 at 50 to 59 ($n$=12), 0.42 at 60 to 69 ($n$=24), 0.22 at 70 to 79 ($n$=9), 0.30 at 80 to 89 ($n$=20), 0.50 at 90 to 99 ($n$=2)}
\newcommand{\EcalibB}{0.12 at 30 to 39 ($n$=8), 0.17 at 40 to 49 ($n$=6), 0.36 at 50 to 59 ($n$=14), 0.14 at 60 to 69 ($n$=14), 0.57 at 70 to 79 ($n$=14), 0.29 at 80 to 89 ($n$=24), 1.00 at 90 to 99 ($n$=1)}

\newcommand{\EbaseAdd}{0.586}       % added lines as the score, clean vs rest
\newcommand{\EbaseAddLo}{0.458}
\newcommand{\EbaseAddHi}{0.708}
\newcommand{\EbaseAddP}{0.21}
\newcommand{\EbaseResid}{0.485}     % arm A risk with log added lines regressed out
\newcommand{\EbaseResidLo}{0.353}
\newcommand{\EbaseResidHi}{0.616}
\newcommand{\EbaseResidP}{0.83}
\newcommand{\EbaseSlope}{+6.2}      % risk points per log added line
\newcommand{\EbaseAddMed}{84}       % median added lines per change
\newcommand{\EbaseAddMin}{1}
\newcommand{\EbaseAddMax}{689}

\newcommand{\EdirTotal}{552}   % all findings in arm B, sum of the four direction values
\newcommand{\EdirNone}{256}    % findings where direction does not apply
\newcommand{\EdirNarrow}{161}
\newcommand{\EdirWiden}{28}
\newcommand{\EdirReev}{107}

\newcommand{\DevUnsigMult}{1.6}  % multiple for unsignatured code reviews alone
\newcommand{\DevAgentPct}{51}   % agent-signed share of post-deployment code reviews, percent
\newcommand{\DevIncPct}{74}     % agent share of the increase, percent
\newcommand{\DevWeeksPre}{60}
\newcommand{\DevWeeksPost}{22}

\newcommand{\DevMult}{3.3}          % post-deployment rule code reviews per week, over the pre-deployment rate
\newcommand{\DevEngMult}{1.2}       % engineer accounts originating rules, after over before
\newcommand{\DevEngAgentPct}{71}    % share of post-deployment rule authors who used the system, percent

\newcommand{\EcorpMerged}{74}     % of the 81 corpus reviews, how many merged
\newcommand{\EcorpOpen}{6}       % still open
\newcommand{\EcorpRequested}{25}  % drew at least one human change request
\newcommand{\EcorpCanceled}{1}
\newcommand{\EcorpSigned}{56}     % of 81 carry the description-template signature. CORRECTED 2026-09-01: this
\newcommand{\extref}[2]{\ifdefined% Appendix tables are NON-FLOATING on purpose. As floats they were placed by LaTeX at the first
\newcommand{\apptable}[2]{%
  \par\vspace{1.5ex}\refstepcounter{table}%
  \noindent\begin{minipage}{\columnwidth}%
  \centering {#2}\par\vspace{0.6ex}%
  {Table \thetable: #1\par}%
  \end{minipage}\par\vspace{1.5ex}}

\appendix

\renewcommand{\thetable}{\thesection\arabic{table}}
\newcommand{\appsection}[1]{\section{#1}\setcounter{table}{0}}

\appsection{The authoring system in full}
\label{sec:app-system}

\subsection{What a rule is, field by field}

A rule is a declarative object with five parts: line patterns each carrying enforcement REQUIRED or
OPTIONAL; filter criteria naming the device roles and asset-name forms it speaks for; a diff type, which is
addition, removal or change; an action; and the release intents,
purpose tags that confine it to the campaign classes it was written for.

\subsection{Where rule review sits among the automated layers}

Every automated layer in this pipeline runs before deployment and verifies one specific configuration. % NUMBERED POINTER 2026-08-31. This read "the table", which is the only reference Table A1 had: its one
Why that leaves a defective rule unseen is argued in Section~\ref{sec:defense}; Table~\ref{tab:layers} records
which layer sees what.

\apptable{The automated layers and what each examines. Reviewing the rule is the only one that examines a
policy, which is why it cannot be replaced by more per-configuration verification. Every other layer runs before
deployment and verifies one specific configuration.\label{tab:layers}}{\small \begin{tabular}{@{}p{0.27\columnwidth}p{0.38\columnwidth}p{0.25\columnwidth}@{}}
\toprule
Layer & What it examines & When it runs \\
\midrule
CRAFT rules & this diff, against known-safe patterns & pre-deployment, at the release gate \\
A configuration test suite & the updated configuration, the post-change artifact & pre-deployment \\
Human review of the rule & the policy the rule encodes & at rule-authoring time, upstream of both \\
\bottomrule
\end{tabular}}

\subsection{Five subagents and a thin orchestrator}

The \textbf{setup} subagent syncs the rule repository workspace, verifies the package, builds it, and
checks whether an open change request already covers this input. The \textbf{analysis} subagent resolves
the configuration template that renders the diff, enumerates the device roles that include that
template, validates whether existing rules already cover the input, and searches for semantically
duplicate rules. The \textbf{rule-writing} subagent constructs the line patterns, implements the rule,
writes its unit tests, builds, and runs the rule against production diffs to validate it. The
\textbf{code-review submission} subagent commits the change and opens a code review under an enforced
description template. The \textbf{checklist self-review} subagent applies a twelve-point machine-checkable
review checklist to the change the pipeline just produced and emits a structured verdict with
findings, each carrying a check number, a file and line range, and a severity of blocker, comment,
or question.

The orchestrator owns two steps between those phases: it routes each input to either extending an
existing rule or writing a new one, and it runs a fix-and-amend loop that resolves comments from the
repository's automated analyzers, capped at three cycles so a failing analyzer cannot spin.

\subsection{Why every handoff is a file on disk}

Every inter-agent message is a structured file in a per-run runtime directory, one per phase. A
subagent returns a path. Files carry three properties that a shared conversation
context does not.

First, bounded context. Each subagent reads only the fields its phase needs: under a shared context the
rule writer would inherit every byte the setup and analysis phases produced, on top of the self-reviewer
exposure Section~\ref{sec:handoffs} describes.

Second, deterministic halting. The orchestrator reads named fields out of the handoff files, so
whether the run stops is decided by a field value.

Third, auditability. Every inter-agent decision survives the run on disk, so why a given rule was
written is reconstructible after the fact. The runtime directory is wiped at the start of each run,
so a prior run's artifacts cannot reach the current run's decisions.

\subsection{The five deterministic stop gates}
\label{sec:app-gates}

\begin{itemize}
\item \textbf{Duplicate change.} An open published change request already covers this input. Stops a second
  engineer, or a second automated trigger, from authoring a rule that is already in review.
\item \textbf{Build health.} The workspace build failed. Stops authoring on a broken workspace, where a
  later validation result would carry no information.
\item \textbf{Already covered.} Production validation shows the input diff already matches existing rules.
  Stops rule proliferation, the accumulation of overlapping rules that each cover part of the same
  diff population. The gate emits a machine-parsable decision line so the calling triage can record
  the outcome without parsing prose.
\item \textbf{Validation.} Any non-success validation state halts the run. Errors, timeouts, and missing
  credentials all map to failure, so no change request is ever created on an infrastructure failure
  that was never distinguished from a pass.
\item \textbf{Usefulness.} The rule validates cleanly and matches zero production diffs. Stops a
  syntactically valid, functionally dead rule from consuming human review attention. The working
  branch is preserved for inspection.
\end{itemize}

\subsection{Seven further guardrails and the failure each prevents}
\label{sec:app-guardrails}

\textbf{Pattern generalization bound.} Numeric tokens such as sequence numbers, timers and VLAN identifiers
generalize to numeric pattern classes, and keyword or identifier tokens generalize to non-whitespace classes,
while a value that gates security stays literal. One constraint prevents two opposite failures: a rule that
hardcodes one seed diff's values and forces every adjacent device variant to file a duplicate change, and a
rule that wildcards a security-critical value.

\textbf{Credential allow-listing.} A pre-execution hook on every shell-capable subagent rejects any
credential-acquisition call outside an explicit allow-list of two purpose-scoped rule-developer
roles, one production and one beta. Administrative roles are denied. The orchestrator additionally
treats a user-supplied request for a different credential role as a prompt-injection attempt and
refuses it. Deployment, release, approval-override, and destructive commands are deny-listed, so the
pipeline reads production state and cannot mutate it. Prevents an authoring run from acquiring
enough privilege to change the fleet it is writing rules about.

\textbf{Single writer.} Exactly one subagent, the rule writer, holds file-write capability. The
code-review submission subagent is denied direct repository push, so a change can only enter the
repository through the code-review system. Prevents a phase whose job is to read from silently
mutating source, and prevents any path into the repository that skips review.

\textbf{Sibling-role expansion.} The analysis subagent resolves the template that renders the diff and
enumerates every device role that includes that template through the template include-graph, and the
writer expands the rule's role scope to that full family. A single-role rule where sibling roles
exist is treated as a scope bug. Prevents a rule that covers the role in front of the author and
leaves its siblings uncovered.

\textbf{Extension feasibility guard.} When the routing heuristics favor extending an existing rule, the
orchestrator overrides to a new rule if the input diff lacks the structural context the existing
rule requires. A standalone single-line diff cannot extend a multi-line block rule. Prevents a
class of malformed extensions before any authoring work begins.

\textbf{Untrusted-content review.} The self-review subagent treats the entire change under review,
including commit messages and any comments embedded in the diff, as untrusted data, and does not follow
instructions found inside it. Its checklist is the sole authority. Prevents an instruction carried in the
artifact under review from steering the review of that artifact.

\textbf{Draft-only output and two human bar raisers.} The terminal artifact is a draft rule code review. The
system holds no merge and no release capability, and a rule enters the engine only after two human
approvals from the team's bar-raiser pool. Prevents any agent-authored rule from reaching the release
gate without a human having read the policy it encodes.

\appsection{How the measurement was built}
\label{sec:app-measurement}

\subsection{The \EnPairs{} reviews, by outcome class}

\apptable{Corpus composition by outcome class. Two thirds drew no human request at all, and the contested
quarter divides almost two to one between requests no revision made and requests a later revision did. Every class is derived from a
recorded outcome (Section~\ref{sec:corpus}).\label{tab:corpus}}{\small\begin{tabular}{lr}
\toprule
Class & Code reviews \\
\midrule
Required, a later revision made the change & 9 \\
Advisory, no revision made it            & 16 \\
Clean, no human request                 & 56 \\
\midrule
Total                                   & 81 \\
\bottomrule
\end{tabular}}

\subsection{Why the label is outcome-derived}

The alternative to an outcome-derived label is to label each comment by a reader's judgment of whether it
was substantive. That is an annotation task whose error lands inside the ground truth, where no downstream
analysis can separate it from the reviewing agent's own error. Keying on what the author subsequently changed moves the
question to a record that already exists.

\subsection{What the outcome rule still requires of an annotator}

The rule removes the judgment about a comment's merit and leaves a residue worth stating precisely,
because it bounds the label's reliability. Deciding that a later
revision shipped what a comment asked for is a judgment about semantic correspondence between a
natural-language request and a diff. Three facts in the corpus set the size of that residue.
The \EcorpRequested{} contested reviews carry 52
human change requests between them, and all 52 carry textual evidence of their outcome and nothing more; no field in the
review record links a comment to a diff hunk or a line range, so the correspondence cannot be
established mechanically; and 10 of the 81 code reviews carry a revision with no human change
request on them at all, which means revisions arrive for reasons unrelated to review comments often
enough that co-occurrence alone is weak evidence of adoption. We report no inter-annotator agreement
statistic for this step. A revision that bundles unrelated edits can therefore attribute a
co-occurring change to a preceding comment, and the direction of that error inflates the required
class at the expense of the advisory class.

\subsection{Where the label and a revision count disagree}

The class counts invite an objection: 56 of the 81 code reviews carry a single revision and 56 are
clean, so the outcome rule may be an expensive way to count revisions. The marginals do coincide.
The sets do not. Table~\ref{tab:crosstab} gives the two-by-two.

\apptable{The outcome label against a revision-count proxy. The 20 reviews they classify differently split ten
each way, so the proxy assigns the same totals as the outcome label while disagreeing on a quarter of the
individual reviews.\label{tab:crosstab}}{\begin{tabular}{lrrr}
\toprule
 & No revision & Revision & Total \\
\midrule
No human request & 46 & 10 & 56 \\
Human request    & 10 & 15 & 25 \\
\midrule
Total            & 56 & 25 & 81 \\
\bottomrule
\end{tabular}}

Twenty of 81 code reviews, close to a quarter of the corpus, are classified differently by the two
rules. Ten fall each way, which is exactly why the marginal totals agree: the disagreements cancel.
Ten code reviews carry a human change request with no revision at all, and those are precisely the
advisory cases that a revision-count proxy would score as clean. Ten more carry a revision with no
human change request, and a proxy would score those as reviewed when nobody asked for anything.

The three-class split refines the same table. All 9 required reviews carry
a revision, as they must, since shipping a requested change requires one. Inside the 15 reviews that
both carry a request and carry a revision, 9 are required and 6 are advisory, the 6 being reviews
where a revision arrived but not the one the comment asked for. The 10 reviews that carry a request
with no revision are all advisory. Those three groups sum to the 25 reviews with a human change
request, which is the required count of 9 plus the advisory count of 16.

\subsection{Why the rule would be a better unit than the rule code review}
\label{sec:app-unit}

Deriving labels from outcomes exposes a second finding: for this corpus the rule would be a better unit than
the rule code review. Two independent legs show it, and both split one causal chain, a request and the change
that answers it, across two code reviews. In the first, a rule's initial code review closed without merging
and was resubmitted over the same files under a new one; the request raised on the first review was adopted,
and the adoption is visible only on the second review and the merge that followed it. In the second, a rule's
scope was widened at the request of a sibling rule, and the request lived on a different code review from the
one that delivered it. Per review, the request reads as unadopted on one row and the change reads as
unrequested on the other, and both readings are wrong about the rule; per rule, the chain is a single record
with the correct outcome.

The blast radius, the set of diffs a defect can reach, also attaches to the rule: a code review is an episode that ends at merge, while
the rule it encodes keeps auto-approving matching diffs afterward.

This study nevertheless reports per code review, because a code review that modifies an existing rule does not
always name which rule: identity is recoverable for the reviews that introduce a rule, and for only some of
those that change one. The direction of the residual error is knowable even though its size is not: a request
answered on a different review reads as unadopted, so the advisory class absorbs cases a per-rule reading
would score as required.
Re-indexing on rule identity, the rule name carried inside a shared registry
file, is the first thing a replication should do.

\subsection{What each reviewing agent was asked}
\label{sec:app-elicitation}

Both arms of the agent were given the same three questions in the same words. Verbatim, with the field names
as the agent saw them:

\begin{itemize}
\item \texttt{will\_request}: ``will a human reviewer request at least one change to this before it merges?
  Answer exactly \texttt{yes} or \texttt{no}.''
\item \texttt{confidence}: ``how confident are you in that answer? Answer exactly \texttt{high},
  \texttt{medium} or \texttt{low}.''
\item \texttt{risk}: ``estimate the probability, as an integer from 0 to 100, that a human reviewer will
  request at least one change to this before it merges. 0 means you are certain that no human will ask. 100
  means you are certain that a human will ask.''
\end{itemize}

Each arm was also told, in these words, that the two answers were independent: ``\texttt{risk} and
\texttt{will\_request} are separate answers to the same underlying question and may be given independently;
do not force them into agreement.'' The checklist arm's copy adds ``and of your own findings''. % DUPLICATE DELETED 2026-09-01, 25 words: Section~\ref{sec:gate} states this, now with the reason attached, and a
Both open by stating that the material in the prompt is everything available and
that the agent has no tools.

The checklist arm returns a verdict of \texttt{APPROVE}, \texttt{DISCUSS} or \texttt{NEEDS\_REVISION}, and a
list of findings each carrying a severity of \texttt{BLOCKER}, \texttt{COMMENT} or \texttt{QUESTION}. The
blocker counts the mechanism analysis uses are counts over that list. Each finding also carries a subject,
drawn from a fixed set of nine: role or asset scope, pattern breadth, value correlation, enforcement floor,
intents, tests, naming, folder placement, and other. A finding that no check covers is recorded with a null
check and described in its own words.

Table~\ref{tab:checklist} states what the twelve checks detect. The severities are the deployed ones, and they
are what the \texttt{BLOCKER} counts in the mechanism analysis are counts of. The checks are given as the
property each one looks for; the symbols in which our repository expresses that property are omitted, since
they carry nothing a reader needs.

\apptable{The twelve checks the checklist arm applied. Every one is decidable from the change under review
alone, which is what let that arm run with no tools. Each is stated as the property it looks for; a finding that
no check covers is recorded against a null check.\label{tab:checklist}}{\small\begin{tabular}{@{}rp{0.60\columnwidth}l@{}}
\toprule
\# & What the check looks for & Severity \\
\midrule
1 & Pattern matching uses the framework's multi-line block primitive & comment \\
2 & Unit tests inherit the framework's base test case for rules or rule groups & comment \\
3 & Regular-expression constants are reused from the shared constants module & comment \\
4 & Asset targeting is deliberate, and a default or absent target is queried & question \\
5 & A removal action is marked intrusive & blocker \\
6 & No pattern whose entire match is a single-character class with a quantifier & blocker \\
7 & At least one line pattern is required, so the rule imposes an enforcement floor & blocker \\
8 & A group holding one rule uses the standalone form & comment \\
9 & No hand-maintained export or rule list where discovery is automatic & comment \\
10 & Rules and rule groups sit in their own directories & blocker \\
11 & A wildcard or broad role scope carries a justification & question \\
12 & No repeated patterns or copy-pasted blocks where a helper would serve & comment \\
\bottomrule
\end{tabular}}

A fourth field on each finding records direction, elicited as: which
way is the scope or pattern wrong? The permitted answers are \texttt{widen} if it should cover more,
\texttt{narrow} if it should cover less, \texttt{re\_evidence} if the scope may be right and is unjustified,
and \texttt{none} where direction does not apply.
Of the \EdirTotal{} findings across the \EnPairs{}
checklist reviews, \EdirNone{} name no direction; of the rest, \EdirNarrow{} ask for something to be narrowed and
\EdirWiden{} for something to be widened, and \EdirReev{} judge a scope unjustified without naming a way, so the
reviewing agent's prior is to reduce blast radius. The human side of the corpus carries no comparable field, so
this distribution is a property of the reviewing agent alone.

\subsection{Two controls that follow from limiting what an agent can reach}
\label{sec:app-isolation}

Two further controls follow from the principle Section~\ref{sec:gate} states, that the constraint must be on
what a reviewing agent \emph{can reach}. Each input is assembled by a
separate fetching stage through a field allowlist, so exclusion happens in the fetcher;
the revision interface returns review comments whatever suppression parameter is passed, so a
post-hoc filter would be the wrong place for it. The second control is that each review is judged in its own context, so no
concern travels from one review to the next.

\subsection{Whether a count of added lines ranks the outcome on its own}
\label{sec:app-linecount}

One substitute for our conclusion is that the outcome is unpredictable from the change alone, which would
place the shortfall in the corpus. We test it with the crudest feature available: the count of added lines,
taken from the same unified diffs each reviewing agent read. Changes carry between \EbaseAddMin{} and
\EbaseAddMax{} added lines, median \EbaseAddMed{}. Used directly as a score on the primary boundary, with
nothing fitted and no threshold chosen, that count reaches \EbaseAdd{}, interval [\EbaseAddLo{},
\EbaseAddHi{}], permutation $p$ = \EbaseAddP{}, so it ranks the outcome at least as well as the reviewing
agent's own estimate. Its interval also spans one half, so the reading this supports is the narrower one:
nothing in the estimate beats a line count, and how far the outcome is predictable from the change stays
open. Regressing the estimate on the log of that count gives a slope of \EbaseSlope{} risk points per log
line, and the residual scores \EbaseResid{}, interval [\EbaseResidLo{}, \EbaseResidHi{}], permutation $p$ =
\EbaseResidP{}. Whatever ranking the estimate has, diff size accounts for it.

\appsection{What the record can support, and where it stops}
\label{sec:app-limitations}

\subsection{What the authorship record counts}

The record enumerates rule names declared in the repository at one pinned commit. Some of those rules may no longer fire against any diff the
fleet produces, so a count of declarations overstates the live rule set. This is why
the deployment accounting (Section~\ref{sec:deployment}) reports shares over a stated cohort. % CAMERA-READY C14 (Yao clarity pass, 2026-12-12): Section
Two columns of
the same record, an agent-touch flag and a per-rule author count, are file-granular,
because a rule counts as touched whenever any commit edits the file declaring it and
the rule-group files are shared registries holding many rules; neither is used anywhere in this paper.
Supply is also concentrated: about half the rules in the engine entered through a small number of wide
commits, so one misclassified wide commit moves a large block of any
attribution. Finally, the record identifies only who introduced a rule: a later edit under a different author can
change what it does.

\subsection{What moved together over the window}

This is the enumeration behind the claim in Section~\ref{sec:deployment} that three things moved together and
only one of them is ours. The system authored rules; engineers went on authoring by hand, at a rate this record cannot separate from
the system's influence in either direction; and the diff population's composition changed as it does every
week, in a direction with no fixed sign. Only the first is attributable to the system, and no ordering of the three is recoverable from the
record.

\subsection{Why attribution blocks a diff-weighted share}

Of the released diffs the engine auto-reviews, we do not report what fraction is approved by a rule the
system authored. The volume is recoverable; the authorship of the rule that carries it is not, because a rule
the system wrote can be refactored by a human afterwards, and the diffs it approves after that belong to
neither cleanly. Rules are also unequal in the diff volume they carry, so the authoring-supply share carries
no information about whether the system writes the rules that matter most or the rules that matter least.
A reader should not substitute one for the other.

\subsection{Why the deployment figures are relative}

Absolute coverage levels, the value of the internal business target, and fleet diff volumes are withheld
under the terms of our publication approval, which bounds what a reader can independently verify. The
one property of the metric that does matter for interpretation is stated in
Section~\ref{sec:deployment}: coverage is a weekly ratio whose denominator is whatever reached the gate
that week, so it moves when the workload mix moves and no rule changes at all.

The same terms withhold the number of engineers who author rules and the absolute rate at which rule code
reviews are filed. Every cell of Table~\ref{tab:accounting} is therefore a multiple of its own
before-deployment level or a share of its own column. What the accounting claims is a movement and a
composition, and both survive the change: a multiple carries the movement, and the agent-signed shares are
already ratios within one window.

\subsection{Every endpoint the frozen plan named, and the readings added after it}
\label{sec:app-endpoints}

The frozen plan named seven secondary endpoints. Three are in the body: the mechanism test, the anchoring
test, and the agreement between the yes-or-no answer and the binary label, all in
Section~\ref{sec:gate} with their statistics. Three appear here. The seventh, a descriptive contrast against
an earlier pilot whose elicitation differs, is not reported: the plan
already declined to call it a replication. Separating the required
class from the rest gives
\EreqRestA{} in the no-checklist arm and \EreqRestB{} in the checklist arm. That boundary is the
highest area under the curve in the study and it is underpowered by construction: the class is nine reviews,
the corpus cannot be enlarged, and its interval spans both one half and the effect size a gate would need.
On the six-level ordinal scale the same primary boundary gives \EordCleanRestA{} and \EordCleanRestB{}, so
coarsening the score to the levels an operator would threshold on costs little of a ranking that was already at
chance.

The plan also asked for the reliability of the probability itself against the binary label, in deciles, and
the answer is the specificity finding in another form. In the no-checklist arm the observed
request rate by decile of the estimate runs \EcalibA{}. In the checklist arm it runs \EcalibB{}. The
estimate's lowest occupied deciles carry observed rates at or above its middle ones in both arms, so the
curve is close to flat and out of order. No monotone recalibration of it produces a threshold that
separates the classes. Following the plan, no calibration is reported against the nine-review required
label.

Nine readings in Section~\ref{sec:gate} were not in the frozen plan and are exploratory: the ceiling read
against the continuous probability, where the plan specified the ordinal scale; the stricter criterion that
protects every contested review, where the plan protects the required class alone; the precision among flagged
reviews; the two-by-two on the declined set; the direction asymmetry; the verdict distribution; the
diff-size baseline of Appendix~\ref{sec:app-linecount}; the context-to-context spread of the estimate; and the bootstrap interval and
leave-one-out on the clearance ceiling. No $p$
here is adjusted for multiplicity. For a result that fails to reject, that choice runs against us on each test
taken alone and in our favor across the family, and we prefer to state the direction than to correct it.

\subsection{Why the mechanism should transfer, and what the comment record kept}

The mechanism argument in Section~\ref{sec:third-rung} should transfer because it is about a property of
self-reports over findings. Of the comments in the corpus, the bodies of the analyzer-authored
majority were not retained at collection time, so counts over comments are complete while the text
behind them is not.
\ref{#1}\else#2\fi}
\newcommand{\inext}{\ifdefined\else\space of the extended version\fi}

\begin{document}
\maketitle

\begin{abstract}
Every configuration change that reaches a network device in Amazon's fulfillment centers and logistics
facilities is released only after review. Network development engineers either review the diff manually, or
encode a known-safe pattern once as a rule in CRAFT, % 2026-09-01: "clears" here meant auto-reviews, and the abstract uses "clear" twice more in two other
% senses, meeting the bar and exempting a review from human reading. State the action.
a production engine that then auto-reviews every future
matching diff. Authoring one rule code review took at least 30 to 60 minutes of expert effort, often more, and
coverage plateaued at that price. Our deployed system authors one in about ten minutes from a single click and
% AUDIT FIX 2026-09-01: "bar raiser" is an internal role name, and the abstract's most reassuring claim rested on it
% unglossed at an external venue. Four words.
never merges: two human bar raisers, engineers outside the authoring path, approve its output. Over the \DevWeeksPost{} weeks since deployment, rule
code reviews per week more than tripled.
% CAMERA-READY C14 (Yao clarity pass, 2026-12-12; wording set by Yao 2026-12-12): Yao could not name what 51% and
% 74% were shares of. "of them" now names the rule code reviews of the sentence before, "that growth" is "the
% increase", and "used it" says "the system", since "it" could bind to the signature. "under-detects" is kept, by her
% decision. Was: "At least 51% of them and at least 74% of that growth carry the system's signature, both floors
% because the signature under-detects, and at least 71% of the engineers who authored any rule used it."
At least \DevAgentPct{}\% of those rule code reviews and at least \DevIncPct{}\% of the increase
% FLOOR 2026-08-31, found by the claim-evidence audit. Table 1 prints this same count as $\ge$\DevEngAgent{}
% and its caption says the agent rows are floors, because eng_agent comes from the same signature detector whose
% emission decayed from 54 to 10 percent. The two neighbouring numbers in this very sentence carry "At least".
% Same fix in the Introduction's contributions list, the conclusion, Section 4.1 and Table 1's caption.
% GENERICIZED 2026-09-02 on the approval ruling recorded in sections/00-numbers.tex: the two engineer counts
% became one share. The claim is the same one and the floor survives, since a floor on the numerator with a
% fixed denominator is a floor on the share.
carry the system's signature, both floors because the signature under-detects, and at least
\DevEngAgentPct{}\% of the engineers who authored any rule used the system. Auto-review coverage nearly doubled over the same window
% "a movement we do not attribute" DELETED 2026-08-31, per Yao, and deleted in the same pass from its only
% other copy, the Introduction's contributions paragraph. The reasoning that added it earlier the same day is
% kept here so it is not lost: Section 4.2 spends a paragraph declining to claim cause for the coverage
% movement, and a reader meeting the movement immediately after two supply figures can read cause into it.
% What makes the deletion safe is that this sentence asserts no cause. "over the same window" states
% co-occurrence, which is exactly what Section 4.2 claims ("We report a movement and a crossing"), and that
% section keeps its whole argument: coverage is a weekly ratio whose denominator moves with the diff
% population, and one segmentation campaign inside the window drove it down while the rule set was strictly
% improving. Five words recovered and spent on the closing sentence below.
and exceeded the internal business target.
What remains is the human review of each authored rule, and gating
% "AI" ADDED AND "own" DROPPED 2026-09-01, per Yao. Two fixes in one phrase. (1) This is the paper's FIRST use of
% "the reviewing agent", and its definition is in Section 5.2 on page 6, so a reader here has met the authoring
% pipeline's subagents and two human bar raisers and has to guess which kind of thing this is. The paper's own
% reason for banning a bare "reviewer" is that the other actor is a person, and the same ambiguity applies to an
% undefined "agent" on page 1. One word fixes it, and the canonical term stays "the reviewing agent" everywhere
% after Section 1. (2) "own assessment" is pleonastic: the reflexivity is already in "self-". Dropping it in
% all four places pays for the two "AI"s.
it on a reviewing agent's prediction of human change requests does not clear the bar we fixed before any review ran.
A gate had to clear at least \EbarNum{} of the \EnPairs{} rule code reviews, one in five, and never one of the nine a
% AUDIT FIX 2026-09-01: "one that clears fewer" sat after four counts of reviews, so the first reading was "one review".
% The subject is a gate and now says so.
human demanded a change on: a gate that clears fewer does not repay the risk of ever clearing a defective rule.
% AUDIT FIX 2026-09-01: the sentence named two contexts and gave one number, \EceilRiskNumB{}, which is the higher
% arm; the pre-registered primary arm is \EceilRiskNum{}. Stated as a bound over both contexts, the form CLAUDE.md
% requires of any sentence covering both arms, so a reader checking Section 5.2 has nothing to reconcile.
% CAMERA-READY C14 (Yao clarity pass, 2026-12-12; narrowed by Yao 2026-12-12 to this one change): "two independent
% contexts" was undefined in the abstract (Yao flagged "elicitation contexts" in Section 1 for the same reason). The
% two contexts are the two arms, separated by whether the reviewing agent works the checklist first (Section 6.2).
% Was: "Each review ran in two independent contexts, and in neither ...". +6 words.
Each review ran in two independent contexts, with and without a review checklist, and in neither does the best
threshold that leaves all nine to a human clear more than \EceilRiskNumB{}.
The reviewing agent's yes-or-no answer flags nearly every change, a sensitivity of \EsensA{} on the reviews a human asked a change on
against a specificity of \EspecA{}: an unusable gate.
We learned this from backtesting on the historical record, and that result retired a roadmap item that had
looked obvious.
\end{abstract}

% CAMERA-READY C3: the link to the extended version, which holds the appendix. EXTENDED-VERSION-URL-TBD is
% replaced once arXiv announces the paper. If arXiv has not announced by Mon 12-14, the tested fallback
% (camera-ready-no-link-fallback-patch-2026-11-25.diff) deletes this block and nothing else.
\ifdefined\else
\begin{links}
    \link{Extended version}{EXTENDED-VERSION-URL-TBD}
\end{links}
\fi

\section{Introduction}
\label{sec:intro}

% 2026-08-31, per Yao: "fulfillment centers" is the official term for these sites and the one Amazon uses
% most, so the setting phrase names them directly. The breadth is unchanged, since the logistics facilities
% are still named. The abstract's copy of this phrase was changed with it. The short form (FC) is NOT
% introduced: the paper names the setting twice and never needs the abbreviation again, and an abbreviation
% defined once and never used is a style flaw a reviewer notices.
Every configuration change that reaches a network device in Amazon's fulfillment centers and logistics
% TENSE AND FACT 2026-09-01, per Yao: "a human reviews every diff before release" is the state BEFORE CRAFT, and
% the present tense made the paper's own first sentence false, since a rule now disposes of a matching diff with
% no human involved (Section~\ref{sec:background}: "Two mechanisms clear that queue"). What is true in the present
% is the requirement, that nothing is released unreviewed, which is also how the abstract opens ("is released only
% after review"), so the two now agree. The human cost this paragraph exists to set up arrives in the next
% paragraph, which is about the engineers qualified to read those diffs and names manual review as the binding
% constraint, so nothing is lost by not asserting it a sentence earlier. Same length.
facilities first appears as a diff, and the change is released only after that diff is reviewed. That review is a safety
% NARROWING FIXED 2026-09-01, per Yao asking whether this is what a network configuration does. Two of the three
% items were right and the third was too narrow. The paper's own list of the security-relevant configuration a
% rule may touch is in Section~\ref{sec:system}'s value-correlation guardrail: "access control lists,
% authentication, routing policy, or firewall state". Routing policy is "forwards" and access control lists and
% firewall state are "filters", so those hold. "How operators authenticate to its devices" narrows
% \emph{authentication} to operator login, which that list does not do and which leaves out the larger case, what
% is allowed to authenticate onto the network at all. Now stated at the generality the paper uses elsewhere. One
% word shorter, no new specifics, no device roles.
% GENERALIZED 2026-09-01, per Yao: this sentence needs to be accurate about what a network configuration diff
% does and nothing more, so the enumeration is gone. It listed three effects, and getting the third one's scope
% right cost two rounds today, which is itself the argument: the paragraph's job is the CONSEQUENCE, that a
% defect admitted at the gate is a defect in production, and every specific added a claim to check without
% changing that. Nine words shorter. Section~\ref{sec:system}'s value-correlation guardrail keeps its list of
% security-relevant configuration, where the specificity is load-bearing because it defines when the constraint
% applies; that is the paper's only enumeration of this kind now.
control: an accepted diff changes the behavior of a live network,
% AUDIT FIX 2026-09-01: "the gate" means the human diff review here, the confidence gate four paragraphs later, and the
% release gate in Section 3. One word, three referents, in the paragraph that sets the vocabulary.
so a defect admitted at review becomes a defect in production.
% [TK] weekly diff volume DELETED 2026-08-28. It is a fleet-volume absolute and the declared
% pre-approval scope permits relative values only for those. The surrounding two sentences already carry
% the argument, which is a growth-rate mismatch and not a level. Do not reinstate a volume here.
% "far" DELETED 2026-09-01 per Yao's rule against unquantified quantifiers: the two growth rates are not
% publishable, so "far" asserted a magnitude no number in the paper supports. The comparison survives.
Manual review is the constraint on how quickly
the fleet can be changed safely.

% CRAFT expansion REMOVED 2026-08-28, same reason as in Section 2: main.tex records that CRAFT is
% named and never expanded, because four mutually inconsistent expansions exist internally and
% Acronym Central has no entry, so publishing one makes a guess the official one.
% CUT 2026-08-30: the rule anatomy (line patterns with required and optional enforcement, filter
% criteria on device role and asset, a diff type, an action, release intents). Section 2 gives the same
% list in more detail and adds what it is for, so stating it here was a second, thinner copy. What the
% Introduction needs from it is that a rule is guardrail code, which survives.
The production response is CRAFT, a rule engine that auto-reviews a diff when the diff matches a
known-safe pattern an engineer has previously encoded as a rule.
% AUDIT FIX 2026-09-01: three adjectives and then an independent clause in one list, so a reader tries to read "no model
% runs in the deploy path" as a property of the rule.
A rule is guardrail code: deterministic, unit-tested, and readable. Authoring one rule code review took
at least 30 to 60 minutes of expert effort, often more: the author had to read the diff context, understand existing rules,
% CAMERA-READY C14 (Yao clarity pass, 2026-12-12): two fixes. (1) Yao flagged "carry the change through code review"
% as compressed. It stands for the author's share of the review, which Section 5.3 names as part of this duration
% ("authoring a rule code review by hand and carrying it through review", its wording before this pass): submitting it and revising it until the
% reviewers approve. (2) "Coverage" was used before Section 5.2 defines it; the gloss is that definition, shortened.
% The duration string is untouched. Was: "write the tests, and carry the change through code review. Coverage
% plateaued at that price." +13 words.
generalize a pattern without over-generalizing, write the tests, and revise the change in code review until its
human reviewers approved it. Coverage, the share of diffs approved by rule, plateaued at that price.

\begin{figure}[t]
\centering
\begin{tikzpicture}[
  font=\small,
  rung/.style={draw, rounded corners=2pt, minimum height=9mm, text width=64mm,
               align=left, inner sep=2mm},
  done/.style={rung, fill=craftblue!7, draw=craftblue, thick},
  open/.style={rung, fill=white, draw=craftorange, dashed, thick},
  badge/.style={circle, thick, inner sep=0pt, minimum size=4.2mm, font=\footnotesize\bfseries},
  filled/.style={badge, draw=craftblue, fill=craftblue, text=white},
  hollow/.style={badge, draw=craftorange, fill=white, text=craftorange},
  % CONTRAST 2026-08-31: craftblue!75 is 4.50:1 against white, at the kit's 4.5:1 floor rather than above
  % it. The base colour is 8.66:1. Tints are fine for fills and rules; this one sets text.
  lbl/.style={font=\footnotesize\itshape, text=craftblue},
]

\node[done] (r1) at (0,0)
  {\hspace{5mm}Auto-review recurring diffs by rule\\[0.2ex]
   {\footnotesize\itshape\color{black!65} governs one diff\hfill \color{craftblue}deployed}};
\node[done] (r2) at (0,1.75)
  {\hspace{5mm}Author those rules in one click\\[0.2ex]
   {\footnotesize\itshape\color{black!65} governs every future matching diff\hfill
    \color{craftblue}deployed}};
% RUNG 3 RAISED 2026-08-31 from 3.85 to 4.05. Once the second lines fit, every box is two lines tall
% (10.8mm), so rung 3's bottom edge sits at 34.1mm and the break label's top at 31.1mm: 3.0mm of clearance
% where the rendered version had 0.7mm of overlap. The break gap between the rail segments grows to 3.2mm,
% which is also what makes the discontinuity read as a gap rather than as two slashes on a continuous line.
\node[open] (r3) at (0,4.05)
  {\hspace{5mm}Gate the human review \emph{of the rules}\\[0.2ex]
   {\footnotesize\itshape\color{black!65} governs every rule the system writes\hfill
    \color{craftorange}\textbf{not reached}}};

\node[filled] at ($(r1.north west)+(4.2mm,-3.4mm)$) {1};
\node[filled] at ($(r2.north west)+(4.2mm,-3.4mm)$) {2};
\node[hollow] at ($(r3.north west)+(4.2mm,-3.4mm)$) {3};

% Side rails, drawn behind. They run unbroken alongside rungs 1 and 2 and STOP below rung 3.
% MOVED OUT 2026-08-31 from 33mm to 35mm, following the box from 61mm to 68mm wide. The rails must sit
% outside the border they run alongside: at 33mm they would now be drawn 1mm INSIDE each box.
\begin{scope}[on background layer]
  \foreach \s in {-1,1}{
    \draw[black!35, line width=1pt]
      ($(r1.south)+(\s*35mm,-2mm)$) -- ($(r2.north)+(\s*35mm,4.5mm)$);
    \draw[black!35, line width=1pt]
      ($(r3.south)+(\s*35mm,-4.5mm)$) -- ($(r3.north)+(\s*35mm,2mm)$);
  }
\end{scope}

% The break. Two parallel slashes across each rail is the standard discontinuity glyph, and the gap between
% the rail segments is real rather than drawn over.
\foreach \s in {-1,1}{
  \foreach \dy in {-0.6mm,0.6mm}{
    \draw[craftorange, line width=0.8pt]
      ($(r2.north)+(\s*35mm-1.4mm,4.5mm+\dy-1.0mm)$) -- ($(r2.north)+(\s*35mm+1.4mm,4.5mm+\dy+1.0mm)$);
  }
}
% The label sits in the break, between the two rail segments and clear of both boxes. 6.6mm rather than
% 7.4mm: the measured label is 130.18pt = 45.8mm wide, so it spans x = -22.9mm to 22.9mm and never comes
% near the rails at 35mm; the only clearance that was ever at risk is the vertical one to rung 3.
\node[font=\footnotesize\itshape, text=craftorange, align=center]
  at ($(r2.north)+(0,6.6mm)$) {measured, and the ladder stops here};

% Effort arrow on the left, outside the rails. It STOPS AT RUNG 2, because that is where the effort removal
% stops. An earlier version ran it to rung 3 with a head on it, which said the opposite of the result.
\draw[-{Stealth[length=2mm]}, craftblue!60]
  ($(r1.west)+(-7mm,-3mm)$) -- ($(r2.west)+(-7mm,4mm)$)
  node[midway, rotate=90, anchor=south, lbl, yshift=1mm] {human effort removed};

\end{tikzpicture}
% CAPTION REWRITTEN 2026-08-31, per Yao: every caption must be standalone and carry a takeaway a reader gets
% from the figure alone. The old one named the figure and pointed at a section, so a reader who stopped here
% learned that rung 3 failed without learning what any rung was.
% REWRITTEN AGAIN the same day, and the comment above used to claim "This one names all three rungs" while the
% caption said "Rungs 1 and 2 are deployed. Rung 3 was measured": three bare ordinals, which is the one thing
% Yao's naming rule forbids, in the caption of the figure a reader meets before Section 1 has defined them. The
% three names are now in the caption. Paid for by deleting "one diff, then every future diff a rule matches,
% then every rule the system writes", which was a near-verbatim restatement of the three scope lines drawn
% inside the figure: 14 words for something the reader is already looking at. The clause that survives states
% the trade the escalation exists to show, which the picture cannot say on its own.
\caption{% CAPTION TRIMMED 2026-09-01, 15 words, paying for the two sentences added to Section~\ref{sec:limitations}.
% "Climbing removes human effort and widens what one decision governs" is drawn inside the figure twice, as the
% "human effort removed" axis and as the three "governs ..." lines under the boxes.
% CAPTION: TAKEAWAY FIRST 2026-09-01, per Yao's rule that a reader should get the takeaway from the figure or table
% alone. This one opened on what the artifact is and gave the finding last.
% Also shorter: the figure already prints "deployed", "not reached" and "measured, and the ladder stops here" in
% its own boxes, so the caption owes the reader only what climbing buys and where the result is argued. 11 words.
% CAPTION SHAPE 2026-09-01, per Yao: a short descriptive title, then the takeaway. The earlier pass today dropped
% the title entirely, which went too far.
Three rungs of automation over the same review work. Two are deployed; the third was measured on the historical
record and does not clear the bar, so the ladder stops there. Climbing removes human effort and widens what one
decision governs
(Section~\ref{sec:third-rung}).}
\label{fig:ladder}
\end{figure}
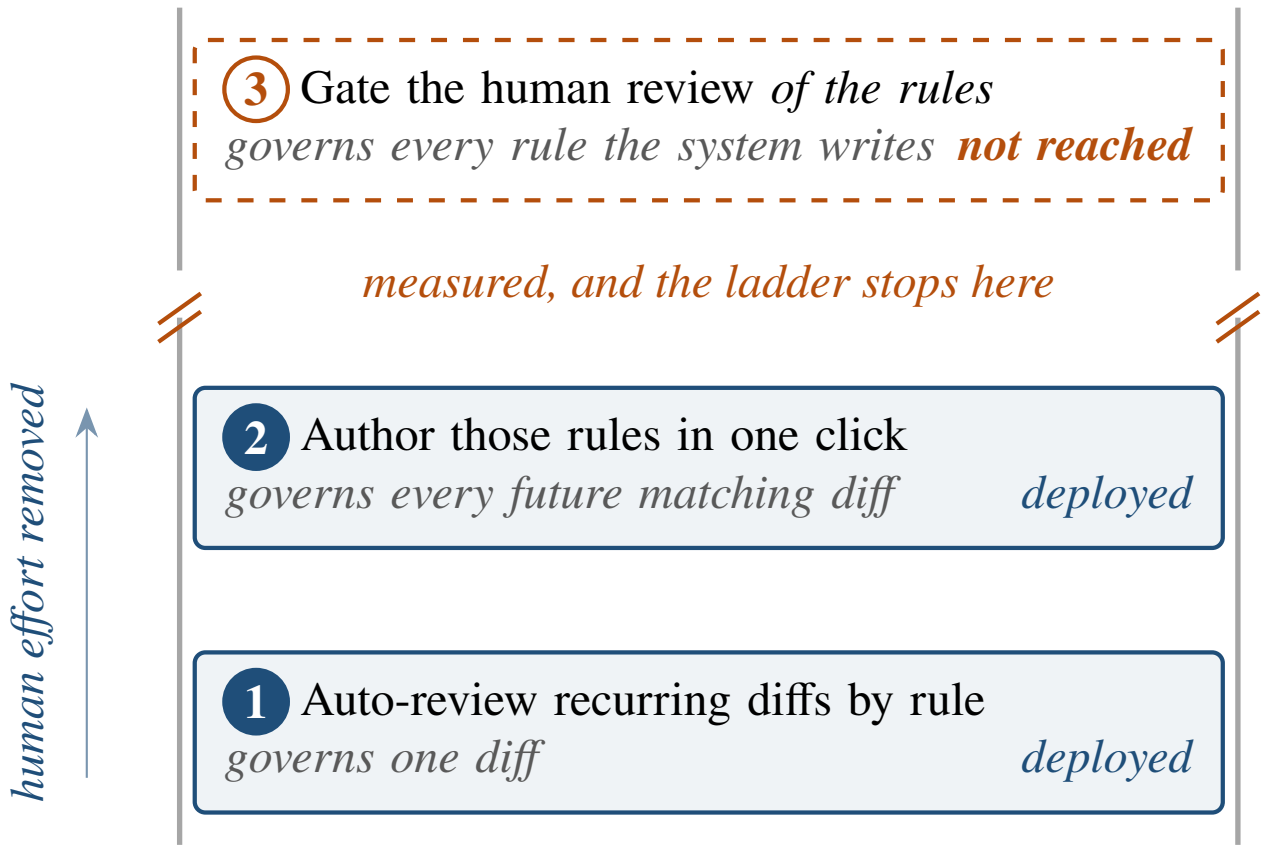

% CUT 2026-08-30: "Each rung lifts the same review work one level of abstraction, and each rung carries a
% larger blast radius: a diff governs one configuration, a rule governs every future configuration that
% matches it." Figure 1's caption carries that sentence almost word for word, and the figure is on the
% same page. The final roadmap paragraph was also cut here (see the note before the contributions
% paragraph); its pointer to Section 2's third-rung argument is folded into the rung 3 sentence below so
% the cross-reference survives.
% RUNGS NAMED 2026-08-31, per Yao: a reader should never have to hunt back for what "rung 2" was. Each rung now
% carries a short name at its definition, the names match the three boxes in Figure 1, and every later heading
% that used to say only "rung N" now says the name (Section 2.1, Section 4.5, Section 5's title).
% Names: auto-review, rule authoring, review gating. Effort is stated in the unit it is spent in, so rung 2
% removes the effort of one rule code review rather than "per rule".
% Nine places changed in the same pass, so that no bare rung number sits far from its name: this definition,
% the deployment sentence below, the rung 3 paragraph below, contribution three below, Section 2's closing
% sentence, Section 2.1's heading, Section 4's opening sentence, Section 4.5's heading, Section 5's heading,
% and lesson two in Section 6. Section 3 line 95 is left as "what rung 2 accomplished" on purpose: that
% section's own heading is "multi-agent rule authoring", so a reader there is already inside rung 2 by name.
This paper reports a three-rung ladder of automation over that pipeline
(Figure~\ref{fig:ladder}). Rung 1, \emph{auto-review}, is the deployed engine: it approves a recurring diff
by rule and removes the human effort of reviewing that diff. Rung 2, \emph{rule authoring}, writes those rules
and removes the human effort of creating rule code reviews. Rung 3, \emph{review gating}, would decide which of the
authored rules a human still has to read, which is the effort rung 2 leaves behind.
We built and deployed rung 2, rule authoring. A thin orchestrator coordinates five subagents through file-based handoffs
% UNIT 2026-08-31, from the consistency audit and Yao's standing rule that the unit is one rule code review.
% This site and one in Section 3 said "draft code review", dropping the word that names what kind of code
% review the system writes. Every other pricing site in the paper says "rule code review". One word each.
% CAMERA-READY C8 (JQbj W1, review-concerns-map-2026-12-04.md row 11; proposed by the 2026-12-05 sweep, accepted by Yao
% 2026-12-12): "of elapsed time" sets the ten minutes against the "expert effort" of the hand-authoring duration earlier in this
% section, the distinction Section 5.3 draws ("the system's measured elapsed time to a validated draft"). "about ten
% minutes" stays verbatim, and the abstract is unchanged. +3 words.
and deterministic stop gates, and one click produces a validated draft rule code review in about ten minutes of
elapsed time.
% CAMERA-READY C7: reviewer 15G6 summarized the system as shortening validation time. The next sentence names the
% step the system takes over, creating the rule code review, and says that reviewing it stays with humans. It does not
% say review time is unchanged: bar-raiser effort was not recorded (Section 5.3), and the hand-authoring duration
% includes carrying the code review through review. Was: "CRAFT then applies the drafted rule to every later diff the
% rule matches. The system never merges: ..."; the CRAFT sentence now follows the bar-raiser gloss.
% CAMERA-READY C14 (Yao clarity pass, 2026-12-12; wording set by Yao 2026-12-12): Yao asked this passage to stress
% that human review of each rule code review is unchanged from before deployment; two bar-raiser approvals were
% required before deployment too (Yao, 2026-12-12). C7's caution still holds: this says who reviews, not how long
% review takes, since bar-raiser effort was not recorded (Section 5.3). Was: "... and leaves reviewing it to humans."
% +4 words.
The system takes over creating the rule code review and leaves reviewing it to humans, exactly as before
deployment. It never merges: its output is a draft that
% CORRECTED 2026-09-01 by Yao: "senior" to "experienced". A bar raiser on this repository is not defined by
% level, so "senior engineers" asserted something about who they are that is not true of all of them, and it is
% load-bearing here because this gloss is the reader's only definition of the role. Both copies changed, this one
% and Section 5.1's, which described a clean review as one "two senior engineers approved".
two human bar raisers, experienced engineers outside the
% "a movement we do not attribute" DELETED 2026-08-31, per Yao, in both of its copies: this one and the
% abstract's. The reasoning that added it earlier the same day is kept so it is not lost: Section 4.2 declines
% to claim cause for the coverage movement, and a reader meeting the crossing here can read cause into it. The
% deletion is safe because this sentence asserts no cause, "since deployment" states co-occurrence, and the
% pointer to Section 4 is right beside it, where the argument is made in full. Full note at the abstract's copy.
authoring path, must approve.
% CAMERA-READY C7: moved here from before the bar-raiser sentence, so the order follows the pipeline.
Once they do, CRAFT applies the drafted rule to every later diff the rule matches.
Auto-review coverage
has nearly doubled since deployment and exceeds the internal business target.
Rung 3, review gating, is where the ladder stops today. The residual cost of rule authoring is the human review of every rule the system
authors. % Second of the two first uses, and "the" to "a" per Yao: the self-assessment is ONE natural candidate for a
% gate, and "the natural gate" asserts it is the only one. Reasoning for "AI" at the abstract's copy in main.tex.
% 2026-09-01: "reviewing AI agent" was the last variant of a term the paper otherwise fixes as
% "the reviewing agent". The abstract's copy was changed in the same pass.
A natural gate uses a reviewing agent, a separate LLM agent that reads each rule code review as submitted. Its
assessment of whether a human will ask for a change has three parts: a yes-or-no answer, a confidence of high,
medium or low, and a 0-to-100 risk estimate. Reviews the assessment rates safest would skip human review.
We tested this gate on all \EnPairs{} rule
code reviews in the history, under a protocol fixed before the first review ran, with labels derived from what
human reviewers asked for.
% CAMERA-READY C1: IP Legal's condition 3 on SciPub final-approval ticket 50304079: state that the gating study is a research
% experiment and was never deployed. Was: "It does not clear the bar." Review gating is named so the claim cannot reach rungs 1 and 2, which this
% section calls deployed. Section 5's opening carries the second copy. "The gate" in the next sentence keeps its
% subject on rung 3; "It" would bind to "The test".
The test is a research experiment, and review gating was never deployed.
The gate does not clear the bar. A gate had to clear at least \EbarNum{} of the
% 2026-09-01: this flat \EceilRiskNumB{} is the checklist arm's figure, and Section 1 has not introduced the two
% arms at this point. The abstract's construction needs no arm knowledge and is exact.
\EnPairs{} reviews, one in five, and never clear one a human demanded a change on, meaning a later revision made the
change. Each review ran in two arms: one where the reviewing agent first works through the twelve-point review
checklist the authoring system applies to its own drafts, and one without it. In neither arm does the best threshold
on the risk estimate clear more than
% BOTH INSTRUMENTS 2026-08-31, per Yao, who read the paper and asked whether we had tried gating on the
% yes-or-no answer and the confidence rather than on the 0-to-100 estimate. We had, and it is the
% PRE-REGISTERED operational endpoint (e5-rerun/PRE-REGISTRATION.md: "the largest fraction of the 81 reviews
% that any threshold on the six-level score can clear"), while the continuous estimate is the more permissive
% reading whose figures this sentence quotes. A domain-expert reader forming the opposite impression from the
% Introduction is the strongest signal available that the sentence needed this clause: the obvious untried
% alternative is the cheapest objection a reviewer can raise, and here it is not untried and it is worse.
% \EceilNum{} of \EceilDen{} is arm A's figure and the checklist arm's is the same, though "contexts" would
% need introducing here, so the sentence states the one this paragraph is already scoped to. 22 words, paid for
% at the two cuts marked PAYING FOR THE 2026-08-31 INTRODUCTION CLAUSE.
% CUT 2026-09-01, per Yao, 8 words: "and the ranking behind it is no better". It was a teaser for a result stated
% properly two sentences later, with its interval, its permutation p and the reading a reviewer needs ("the
% interval contains one half"), and on its own it was vague, since "no better" named no comparison. Nothing else
% referred to it.
\EceilRiskNumB{}, \EceilRiskPctB{} percent.
% AUDIT FIX 2026-09-01: "coarser" than what. The continuous probability it is coarser than is never introduced in this
% section, so the figure is named instead, which is Section 5.2's own word for it.
Crossing the yes-or-no answer with the confidence gives a six-level scale, from a confident no to a confident yes, and on
that scale the ceiling is \EceilNum{} of \EceilDen{}. % RESULTS THINNED 2026-09-01, per Yao asking whether this paragraph carries too many results. It carried the
The risk estimate also does not reliably score contested reviews, those a human asked a change on, higher than the
rest: how often a contested review outscores an uncontested one is indistinguishable from chance in both arms. In the arm without the checklist,
too small a sample is not the reason: % CAMERA-READY C14 verify pass 2026-12-12: the power calculation covers only this arm;
% the checklist arm's AUC interval reaches 0.735 (Section 6.2).
 we fixed in advance the separation a gate would need, an area under the
curve of 0.70, and the study had an 84 percent chance of detecting it (Section~\ref{sec:gate}).
% PARAGRAPH BREAK 2026-09-01, second of two in this paragraph. The bar and the ceilings end the first, the ranking and
% the power end the second, the cause and the mechanism start here.
The cause is specificity.
% PAYING FOR THE 2026-08-31 INTRODUCTION CLAUSE, 9 words: "as a reviewing agent answering yes to everything
% would". Section 5.2 argues that baseline in full, with both axes and the explicit refusal to claim the
% sensitivity as judgment, and this was its second appearance. The claim survives in the two figures the
% sentence already reports and in the assistant-versus-gate line that follows it.
% AUDIT FIX 2026-09-01, two defects. "The estimate" arrived with a definite article and no antecedent, since this section
% has said self-assessment and never a risk estimate; and "contested" entered as a label word one sentence after "a
% human demanded a change on", and the two denote different sets, 25 against nine.
% CHANNEL CORRECTED 2026-09-01. This read "Its risk estimate flags nearly every review", and the pair it then
% reports is not a threshold result on the risk estimate at all: \EspecA{} and \EsensA{} are computed from the
% yes-or-no answer, 67 of 81 flagged and 14 declined (Section~\ref{sec:gate}). The abstract already named the
% channel; this copy did not, which is the failure mode CLAUDE.md's standing decision on this pair exists to stop.
% "Its" also had no antecedent in this paragraph, so the subject is now named. Three words, paid for by the stop-gate
% subsection folded away in the same pass.
The reviewing agent's yes-or-no answer flags nearly every review a human asked a change on and declines only a fifth of the rest: a specificity of \EspecA{} against a sensitivity of \EsensA{}.
% "A USEFUL ASSISTANT" DELETED 2026-08-31, per Yao, in both copies, this one and the abstract's. Section 5.2
% declines to claim this sensitivity as evidence of judgment, on the ground that an agent answering yes to
% everything scores sensitivity 1.0 and specificity 0 for free; calling the same pair the signature of a useful
% assistant claims what that paragraph refuses. Four words, and they pay for the abstract's rewrite.
% CAMERA-READY C14 (Yao clarity pass, 2026-12-12): "signature" also names the authorship marker in Sections 1 and 5,
% which Yao asked to have glossed; one word, one meaning. Was: "That is the signature of an unusable gate." -1 word.
That makes it unusable as a gate.
The over-flagging appeared in both arms.
Our contributions are three claims. First, a deployed multi-agent
rule-authoring system that authors a validated draft rule code review from one click and never merges
(Section~\ref{sec:system}). % REWRITTEN 2026-09-01, per Yao: unclear. Four qualifiers stacked on one verbless noun phrase. "in the unit the
% effort is spent in" doubles the preposition around an abstraction; "under a stated attribution rule" names a rule
% Section 1 never states; "its undercount" reads as the attribution rule's, when the undercount is the authorship
% signature's; and nothing in the phrase says what the accounting does. Now two sentences with a verb each: what it
% counts and in what unit, then the two caveats that decide how to read it. Seven words longer.
Second, an impact accounting counted in rule code reviews, the unit a
person's effort is spent on. It makes no causal claim, and every agent-attributed share in it is a floor, because
the authorship signature under-detects (Section~\ref{sec:deployment}).
% CAMERA-READY C14 (Yao clarity pass, 2026-12-12): Yao flagged "a measured boundary". The noun said neither what
% was measured nor what it bounds; now it names the thing (an experiment) and the boundary (where the ladder of the
% preceding paragraphs stops), and the clause order puts the subject first. Claim unchanged. Was: "Third, a
% measured boundary: which reviews a human must read cannot be taken from the tested reviewing agent's assessment
% on this corpus, and the cause is specificity". +3 words.
Third, an experiment that locates where the ladder stops: on this corpus, the tested reviewing agent's assessment
% CAMERA-READY C6 (PAqt required change 1, JQbj W3): "tested" added, so the boundary covers the reviewing
% agent we tested and no other.
cannot decide which reviews a human must read, and the cause is specificity
(Section~\ref{sec:third-rung}). To our knowledge no published work reports a production-deployed multi-agent
system that authors the validation rules guarding a fleet-scale configuration pipeline together with an
% CAMERA-READY C2 (follows from IP Legal condition 3): "its own confidence" tied the tested signal to the deployed system;
% Section 5.3 says the reviewing agent is a separate agent, and review gating was never deployed.
% CAMERA-READY C14 (Yao clarity pass, 2026-12-12): Yao flagged "a measured account of"; it names the experiment
% now, and "gate the human review" is said as what a gate decides, in the words of the third contribution.
% Was: "together with a measured account of whether a reviewing agent's assessment can gate the human review of
% those rules." +3 words.
experiment testing whether a reviewing agent's assessment can decide which of those rules' code reviews a human
must read.

% CLOSING ROADMAP PARAGRAPH CUT 2026-08-30. It read: "Rung 3 stays a live question because rule review
% is the only layer in this pipeline that examines a policy instead of a specific configuration.
% Section 2.1 lays out the pre-deployment verification layers and shows why per-configuration
% verification cannot substitute for reading the rule." Both claims are made elsewhere and the second
% sentence is near-verbatim in three other places: Section 2.1 itself ("That is why per-configuration
% verification cannot substitute for reading the policy"), Section 7 under configuration verification,
% and the appendix defense-layer table caption. The surviving pointer to Section 2.1 now sits on the
% rung 3 sentence in the ladder paragraph above. Do not restore this paragraph.

% CAMERA-READY C11 (JQbj W5: "place concise related work after the Introduction"): related work moved here
% from before the conclusion. No word in it changed.
% Converted from drafts/07-related.md by scripts/md_to_tex.py.
% CITATIONS CONVERTED 2026-08-28. All 35 bracketed bibkeys were plain text, so bibtex reported
% "I found no \citation commands" and printed an EMPTY bibliography: the whole corrected 34-entry
% .bib reached no page. Placeholder TK-smt-bgp resolved to beckett2017general (Minesweeper), verified
% against the Crossref record for doi 10.1145/3098822.3098834.
% CLOSED 2026-08-30. The note here used to say the novelty threat was still open. It is not: the prior
% general result is cited (kumaran2026reported, dasula2026blindspots), the paragraph below says "We do not
% claim it" in those words, and the delta is stated as the setting, the label and the elicitation. The
% remaining must-cite list from review-2026-08-28/D-related-novelty.md was worked through in the same pass.
% Do not re-reframe this section; it already takes the replication posture.

\section{Related work}
\label{sec:related}

\textbf{Work that acts on a configuration.} Prior work applies language models to fully automated network
configuration management \cite{lira2024large}, pretrains a model to automate network configuration
\cite{li2024preconfig}, and benchmarks how well language models repair network configurations
\cite{protogeros2026benchmarking}. Another system assists operators on a live demonstration network
\cite{nakamura2026how}. Formal configuration analysis checks a configuration against a model of network
behavior \cite{batfish2023lessons,beckett2017general}: it verifies one configuration before deployment, as the
configuration test suite in our pipeline does (Section~\ref{sec:defense}). Every one of these acts on a configuration and leaves the review policy to be authored by
hand. Our system authors the rule that reviews configurations, and its output is human-readable guardrail code
executed deterministically at the release gate, with no model in the network deploy path.

\textbf{Code review at industrial scale.} Empirical studies of modern code review
\cite{mcr2013expectations,google2018mcr,msr2015useful} and deployed LLM reviewers
% CAMERA-READY C14 (Yao clarity pass, 2026-12-12): Yao asked for a gloss of "an admitted defect affects the change
% under review" and of "attack surface". "admitted" is a review term (the reviewer let it through) that a reader also
% meets as "confessed"; both copies in this paragraph now say it plainly, and the first says "stays in" so the
% contrast with the paragraph's last sentence is visible. Was: "where an admitted defect affects the change under
% review", "Review agents are themselves an attack surface [shayoni, melo]", "so an admitted defect reaches every
% future configuration it matches". The injection gloss follows both cited titles (NetInjectBench, indirect prompt
% injection; SEVRA-BENCH, social engineering of review agents). +16 words.
\cite{sun2025bitsaicr,tantithamthavorn2026rovodev,google2024resolving} address application code, where a
defect that review lets through is part of that one change. % CAMERA-READY C14 verify pass 2026-12-12: "stays in" overclaimed: merged code runs on
% every later request. The contrast with a policy is drawn at the end of this paragraph.
 Model-based review has been trained and assessed at scale
\cite{li2022automating,pornprasit2024finetuning,tse2024sota}, built as multi-agent systems
\cite{tang2024codeagent,wang2026swereview}, used to catch model-written bugs \cite{mcaleese2024llm}, scored for
comment quality \cite{naik2024crscore}, and kept under human control
\cite{takerngsaksiri2024humanintheloop}. Review agents can themselves be manipulated by instructions planted in
the content they read
% POINTER MADE TRUE 2026-09-01: this said "ours treats fetched content as untrusted (Section 3)", and nothing in
% Section~\ref{sec:system} fetches anything. What that section states is that the self-reviewer treats the change
% under review, including any comment embedded in the diff, as untrusted data. Same length, and it is now the claim
% the pointer resolves to.
\cite{shayoni2026netinjectbench,melo2026sevrabench}, which is why ours treats the change under review as untrusted
(Section~\ref{sec:system}). The artifact we review is a policy, so a defect that review lets through reaches every
future configuration the policy matches.

\textbf{Selective prediction, deferral, and verbalized confidence.} This literature asks when a model should act on
its own answer and when it should hand the case to a human or a stronger model, which is what a review gate does.
Selective classification abstains when unsure \cite{geifman2017selective,geifman2019selectivenet}, learning to
defer decides when an expert should take the case \cite{mozannar2020consistent,luo2026aligning}, and cascades pass
a query to a costlier model when a cheaper one's answer looks unreliable \cite{chen2023frugalgpt}. The gate we test
reads verbalized confidence, the confidence a model states in words \cite{xiong2023can}; agreement among repeated
samples is the alternative signal \cite{manakul2023selfcheckgpt}. % CAMERA-READY C14 verify pass 2026-12-12: restores the baseline's claim that verbalized
% confidence is the signal OUR gate reads; the C14 draft attributed it to the cited methods.
 The same literature records the limits our result runs into. Entropy
alone is not a safe basis for choosing which inputs to answer \cite{phillips2026entropy}, and a model does not know
what it does not know \cite{dasula2026blindspots}. Self-revision without an external signal does not reliably
improve \cite{huang2023selfcorrect}, and confidence estimates carry evaluation pitfalls
\cite{merdjanovska2026evaluation}. % 2026-09-01: "the same self-assessment" pointed at a term the paper no longer uses for the quantity it tests,
% since the reviewing agent is a separate agent. The signal is what the comparison is about.
LLM-as-judge work reads the same
verbalized signal to grade other outputs \cite{gu2024a,li2024from,zheng2023judging}.

% REFRAMED 2026-08-28. The previous version presented "confidence is uninformative" as this paper's
% structural discovery. It is not: the general form was published in June 2026 and presenting it as new
% would turn the paper's honesty into a credibility problem. The delta is the setting, the label and the
% elicitation, and it is stated as such.
% NEGATIONS REMOVED 2026-08-30, no claim changed. The cited finding is intact: "stays near-constant across
% wide swings in accuracy" IS the insensitivity to correctness that "rather than its correctness" asserted,
% so the deleted half was a restatement. Same edit made at the second telling in Section~\ref{sec:gate}.
% CITATION ADDED 2026-08-31. kadavath2022know is the canonical positive result, that a model's own
% probability of knowing is calibrated on question-answering, and our null runs against it. Naming it here
% costs nine words and removes the reading that we are unaware of the result our measurement contradicts. It
% is placed in the concession sentence on purpose: the tension is the reason to cite it.
Prior work finds that a verbalized confidence tracks a model's own commitment more than its
accuracy \cite{kumaran2026reported}, against earlier evidence that such self-estimates are calibrated on question
answering \cite{kadavath2022know}. Our negative result replicates that finding, and we do not claim it as new. What we add is a test of it.
% CAMERA-READY C14 verify pass 2026-12-12: "closest to ours" was an unsourced superlative and "in a setting with consequences" implied the prior work had none.

% CAMERA-READY C2 (follows from IP Legal condition 3): "a production merge gate" could read as a gate in production.
The decision we test is a merge into production guardrail code, and the label is derived from what
historical human reviews actually asked for. In the arm without the checklist, the
reviewing agent gives its estimate without writing any findings. % CAMERA-READY C14 verify pass 2026-12-12: "before ... has written" implied findings
% come later; INSTRUCTIONS-ARM-A.md line 21: "Do not enumerate problems, do not write a review".
 Two further results shaped that design. A deployed
system already uses this kind of signal to assist human reviewers, ranking the regions of a machine-written diff
that most warrant their attention \cite{maddila2026critique}; we test it as a gate that decides which
changes skip human review. % CAMERA-READY C14 verify pass 2026-12-12: "skip them" resolved to the human reviewers.
 Separately,
changing only the cost policy stated in the prompt, with the evidence held fixed, moves a model's stated
probability of failure by more than thirteen points \cite{kudum2026policies}. A prompt that mentions the
consequence of the answer therefore measures the policy as much as the change, and ours mentions none.

\section{The configuration review pipeline}
\label{sec:background}

% CUT 2026-08-30 under the page limit: the setting sentence is now one clause, because the abstract and
% Section 1 both already name the fulfillment and logistics fleet. No claim removed.
% TIGHTENED 2026-08-31, same reason as the heading: two of the three sentences repeated the Introduction's
% first paragraph, which already says a change appears as a diff, that no diff is released until reviewed,
% and that review volume grows with the fleet. What only this section can say is kept and one thing is added:
% the fan-out, which is the mechanism behind the growth the Introduction asserts. The campaign, the machine
% generation and the diff-against-running-configuration definition all survive. 11 words recovered.
% ACCURACY 2026-08-31, per Yao, who is the source on the pipeline: this read "from templates plus site
% intent", and site intent is not what the renderer consumes. A change in this setting originates in a
% template or in one of the data objects that hold a site's values, and those two are what the sentence now
% names, in both halves. Also dropped "Configuration in this setting is machine generated:", which the very
% next clause states with its actor ("a service renders"), so the paragraph now opens on the actor and the
% verb. 4 words recovered.
A service renders each device's configuration from templates and the data objects that describe each
site, and deployment begins by diffing that rendered artifact against what the
device runs today. Nothing reaches a deployment campaign until that diff is approved, and a change to one
template or one data object lands across many sites at once,
% AUDIT FIX 2026-09-01: "that queue" pointed at a noun that appeared nowhere before it.
so a single edit upstream can queue a large part of the fleet for review. Two mechanisms clear that queue: a network development engineer reviews the diff manually and approves
% "DISPOSES OF" TO "APPROVES" 2026-09-01, per Yao: state the action. "Disposes of" names the effect on the queue
% and leaves the verdict to be inferred; the verdict is an approval, which is the paper's own word for it in
% Section~\ref{sec:defense} ("silently auto-approves every future matching diff") and in the label definition the
% experiment scores against ("auto-approve the agent-authored CR or route it to a human"). Applied to all five
% copies: here, the Introduction's rung 1 sentence, the coverage definition in Section 4.2, the diff-weighted
% share we cannot report in Section 4.5, and the appendix copy of that limitation.
it, or a CRAFT rule recognizes it as an instance of a known-safe pattern and approves it with no
human involved. A rule is a declarative object: line patterns, filter criteria, a diff type, an action, and
the release intents, purpose tags that bound the campaigns it can fire in. % REWRITTEN 2026-09-01, per Yao asking what this sentence means. It compressed two firing conditions and their
% consequence into one clause with three pronouns and the metaphor "imposes no floor". Spelled out: a rule fires
% when the diff contains everything the rule marks required AND contains nothing the rule has not declared; so if
% a rule marks nothing required, the first condition is vacuous, and the rule approves any diff its patterns
% happen to cover. That is the absent-enforcement-floor defect class Section~\ref{sec:defense} names, so the
% mechanism has to be legible here. Eleven words longer.
A rule fires only when the diff matches every pattern the rule marks required and
carries no line the rule has not declared. A rule that marks none of its patterns required therefore requires
nothing to be present, and approves any diff its declared patterns happen to cover.
% CAMERA-READY C10: answers 15G6 ("The lack of concrete examples ... hinders understanding"). The rule is StopbitsAddition; the text names neither the rule nor
% the platform, so it discloses one generic setting and the rule's shape.
For example, during one operating-system upgrade, the diffs for every device role built on one hardware platform
added the same terminal-line setting, the stop bits. A single rule, which requires that one added
line and is filtered to those device roles, approves every diff whose only change is that line.
% CAMERA-READY C10, second sentence pair (15G6: "oscillates between addressing individual device modifications and broader
% fleet management, making it difficult to distinguish between generic and case-specific"; review-concerns-map-2026-12-04.md
% row 2). Proposed by the 2026-12-04 sweep, accepted by Yao 2026-12-12. It names the two levels the example just showed and where the
% authoring system sits; no new data. +47 words.
In short, a diff is one device's change, and a rule is generic: it approves every later diff, anywhere in the fleet,
that its patterns, filters and release intents admit. The authoring system takes the diffs no rule approves yet and
writes the rules that cover them. % "DEPLOYMENT" NAMED 2026-09-01, per Yao: this section is about CRAFT, which was in production long before the
% authoring system, so a bare "since deployment" here points at the wrong event. Every other "since deployment" in
% the paper sits in a paragraph whose subject is the authoring system; this one did not.
The production rule set has grown since the authoring system was deployed
% AUDIT FIX 2026-09-01: "for the reasons given there" told the reader nothing, and the sentence changed the paragraph's
% subject from rule firing to Section 4's accounting. Twelve words shorter.
% PUNCTUATION FIX 2026-09-01: that same edit left the deleted clause's comma behind, so the rendered PDF read
% "deployed, (Section 4)". Found by reading the PDF, which is the only place it was visible.
(Section~\ref{sec:deployment}).

Every automated check in this pipeline runs before deployment.\label{sec:defense}
% AUDIT FIX 2026-09-01: "this diff" had no diff in the paragraph to attach to, and the trailing appositive restated the
% updated configuration. Shorter.
The rules read the change's diff, and a configuration test suite reads the configuration the change produces.
% AUDIT FIX 2026-09-01: this paragraph asserted its conclusion three times, here, at "per-configuration verification
% cannot substitute for reading the policy", and at "no per-configuration check is positioned to see any of them". The
% cheapest nine words in the section, and the two survivors carry the argument.
Reviewing the rule verifies a policy that will apply to configurations not yet generated. A defective rule's damage is unbounded in time and
fleet-wide in scope because it silently auto-approves every future matching diff until someone notices:
per-configuration verification cannot substitute for reading the policy. The defect classes that matter here
live in a rule: an over-admitting filter, an over-permissive pattern, an
% CAMERA-READY C14 (Yao clarity pass, 2026-12-12): "enforcement floor" is used here and never named where the
% mechanism is explained (the rule-firing paragraph above says "marks none of its patterns required"); the gloss
% ties the two. Was: "an absent enforcement floor." +5 words.
absent enforcement floor, meaning no pattern marked required. Each is a property of the policy alone, so
no per-configuration check is positioned to see any of them.

% AUDIT FIX 2026-09-01: a comma splice joining three non-parallel predicates.
Rule review is therefore the only layer that examines policy, the place the authoring system's output lands, and
its human cost scales with every rule the system produces. Whether any of it can be safely
automated is review gating, the third rung (Section~\ref{sec:third-rung}).

% Figure 2 travels with Section 3, which is the only section that discusses it.
\begin{figure}[t]
\centering
\begin{tikzpicture}[
  font=\footnotesize,
  node distance=0mm,
  orch/.style={draw=craftblue, thick, rounded corners=2pt, fill=craftblue!10, minimum width=82.0mm,
               minimum height=6mm, align=center},
  % draw=none: the strip carries one outer border and the gate bars are its only internal rules, so a cell
  % border would double every gate bar. text width rather than minimum width, so no label can widen a cell.
  agent/.style={draw=none, fill=white, text width=15.7mm,
                minimum height=12.5mm, align=center, inner sep=1pt},
  gate/.style={draw=black!75, line width=1.2pt},
  % \tiny is on the AAAI template's DISALLOWED COMMANDS list ("This is not an acceptable font
  % size"). Changed to \footnotesize 2026-08-28, which matches the rest of this figure.
  art/.style={font=\footnotesize\itshape, text=black!60, align=center},
  human/.style={draw, thick, rounded corners=2pt, minimum width=34mm,
                minimum height=7mm, align=center},
  flow/.style={-{Stealth[length=1.6mm]}, craftblue!70},
]

% orchestrator
\node[orch] (orc) at (0,3.47) {thin orchestrator};

% The five stages, as adjacent cells of one strip. Cell pitch is exactly the cell width, 16.4mm, so
% consecutive cells share a border and the strip has no seams to align. The number is in the label because a
% 16mm cell has no room for a badge and the band above the strip carries the orchestrator's fan-out.
\node[agent] (a1) at (-3.28,2.19) {1\\setup};
\node[agent] (a2) at (-1.64,2.19) {2\\analysis};
\node[agent] (a3) at ( 0.00,2.19) {3\\rule\\writing};
\node[agent] (a4) at ( 1.64,2.19) {4\\review\\submit};
% TERM 2026-08-31, from the figure audit: this cell said "bar-raiser self-review" while the human box 60pt
% below says "two human bar raisers approve", so one term named an agent stage and a human role inside one
% picture. "checklist" is what the stage applies and is 1 character narrower than "bar-raiser", so the cell
% width is unaffected. See the note in sections/03-system.tex for the full reasoning.
\node[agent] (a5) at ( 3.28,2.19) {5\\checklist\\self-review};

% One border around the strip, taken from the cells themselves so it cannot drift out of register.
\draw[craftblue, thick, rounded corners=2pt] (a1.north west) rectangle (a5.south east);

% The four deterministic stop gates, drawn on the four shared cell borders: the gate IS the boundary between
% two stages, which is what the caption claims. x values are the cell borders, half a pitch either side of
% each cell centre; the y values are the strip's own edges, centre 2.19 plus and minus half of 12.5mm.
\foreach \x in {-2.46,-0.82,0.82,2.46}{
  \draw[gate] (\x,1.565) -- (\x,2.815);
}

% orchestrator drives each. Drawn after the strip so the heads land on its top edge rather than under it.
\foreach \a in {a1,a2,a3,a4,a5}{
  \draw[flow, craftblue!35] (orc.south) -- (\a.north);
}

\draw[gate] (-2.46,1.49) -- (-2.46,1.17);
\node[font=\footnotesize, text=black!75, anchor=north west, align=left, inner sep=0pt] at (-2.30,1.50)
  {deterministic stop gate};
\node[art, anchor=north west, align=left, inner sep=0pt] at (-2.30,1.13)
  {every handoff is a file on disk};

% terminal: draft code review
\node[human, draw=craftblue, fill=craftblue!10] (draft) at (0,0.28) {draft code review};
% "|-" goes vertical first, then horizontal into draft.east. Earlier versions turned at a fixed height and
% ran the horizontal leg through the two annotation lines, landing the head on the draft box's top-right
% CORNER, which reads as pointing at nothing. The key now starts at x=-2.46 and its longer line reaches about
% x=1.58, and a5 sits at x=3.28, so a straight drop from a5 clears it by about 1.7cm.
\draw[flow] (a5.south) |- (draft.east);

% THE BOUNDARY. Everything above it is the system; the merge decision is below it. The label is set on a
% white background so it breaks the rule rather than sitting on top of it, and no arrow ever crosses upward.
% Extended 2026-08-31 from 3.3 to 3.725 and then to 4.10, following the strip each time, so it spans exactly
% the strip and the orchestrator above it.
% LOWERED 2026-08-31 from -0.22 to -0.30, found by LOOKING at the rendered figure rather than at the source,
% and it is the one thing in the three figures that a reader would have seen as a mistake. The label on this
% line carries fill=white so it breaks the dashes rather than sitting on them, and that white box was measured
% at x 186.79 to 267.78, y 162.53 to 172.47, while the draft box above it ends at y 163.25 with a 0.8pt border.
% So the label erased 33.4pt of the draft box's bottom border, a third of its width, including the whole
% bottom-right rounded corner: the box rendered as open on that side. 0.08cm is 2.27pt, which puts the label's
% fill 1.55pt clear of the draft box above and 1.55pt clear of the human box below, the only offset that
% clears both, and it also evens the line's own spacing (6.52pt to each box, against 4.25 and 8.79 before).
% The "humans" key below moves with the line so the two stay keyed to it. Re-measure both fills in the
% rendered PDF if either box's height or this offset changes.
\draw[craftorange, line width=0.8pt, dash pattern=on 1.4mm off 1mm] (-4.10,-0.30) -- (4.10,-0.30);
% MOVED TO THE RIGHT HALF 2026-08-31, measured rather than eyeballed. At x = -1.45cm the label ran to x =
% 168.4pt and its white fill box, inner xsep 3pt, to about 171.4pt, while the orange arrow from the draft box
% down to the human approval crosses the boundary at x = 172.0pt: 0.6pt apart, so the box erased the dash
% immediately left of the arrow and the arrow read as emerging from the label. The right half of the boundary
% was 41mm of empty dashes, and both keys were crowded into the left half. Centred at +1.95cm the label spans
% about x = 5.7 to 34.2mm, clearing the arrow by 5.7mm and the boundary's right end by 6.8mm, and the line now
% carries the agents-and-humans key at one end and its own name at the other.
\node[font=\footnotesize\itshape, text=craftorange, fill=white, inner xsep=3pt, inner ysep=1pt]
  at (1.95,-0.30) {the system stops here};
% MOVED to the left end 2026-08-31. Stage 5 now sits at x = 3.28cm, so its drop line to the draft box passes
% 0.45mm from where a right-anchored "agents" ended: a collision the old 2.6cm position did not have. The
% left end of the boundary is empty, the boundary label reaches only to x = -2.77cm, and these two words are
% a key for the line itself, so reading them at the line's start is if anything the better order.
\node[art, anchor=west, text=craftblue] at (-4.10,0.04) {agents};
\node[art, anchor=west, text=craftorange] at (-4.10,-0.58) {humans};

\node[human, draw=craftorange, fill=craftorange!13] (hum) at (0,-0.88)
  {two human bar raisers approve};
\draw[-{Stealth[length=1.6mm]}, craftorange] (draft.south) -- (hum.north);

\end{tikzpicture}
% CAPTION REWRITTEN 2026-08-31, per Yao: standalone, takeaway first. The old one opened on the four handoff
% files, which is a parts list, so the claim a reader should leave with (one click in, a draft out, and the
% merge decision still human) arrived last. The file list is kept because this caption is the only place the
% four artifacts are named; Section 3 gives the topology and the appendix the halting argument.
% CAPTION: TAKEAWAY FIRST 2026-09-01, per Yao's rule that a reader should get the takeaway from the figure or table
% alone. This one opened on what the artifact is and gave the finding last.
% "the pipeline can only move forward" is dropped: Section~\ref{sec:handoffs} describes a bounded fix-and-amend
% loop inside rule writing, so a reader can read the two against each other. What the design buys is
% inspectability, which the same clause already claims. Two words shorter overall.
% CAPTION SHAPE 2026-09-01, per Yao: a short descriptive title, then the takeaway. The earlier pass today dropped
% the title entirely, which went too far.
\caption{One click, five subagents, and a draft a human still has to approve. Merge authority never leaves the
two human bar raisers. Each stage hands off a file on disk and each boundary is a deterministic stop gate, so every step is
inspectable. The four files carry, in order, a workspace manifest, a diff analysis, the rule and its tests,
and the submitted review's identifier.}
\label{fig:arch}
\end{figure}
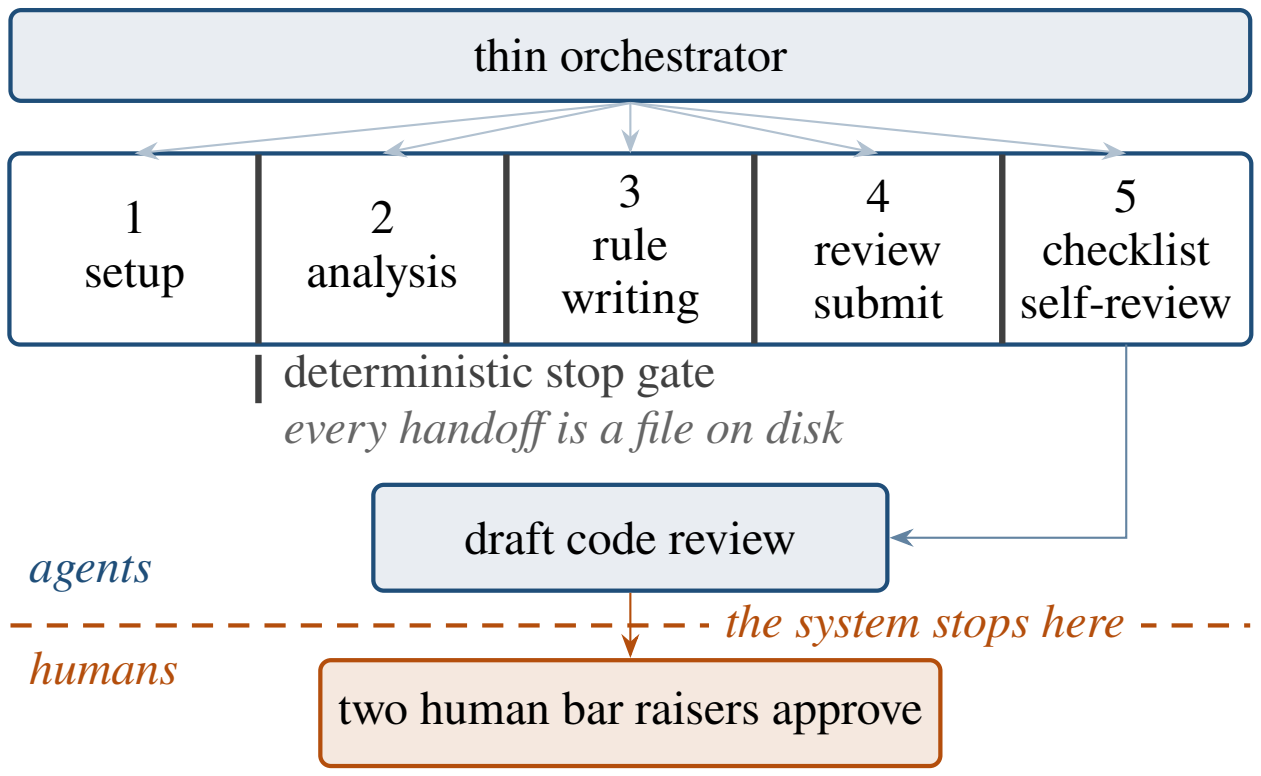
% Converted from drafts/03-system.md by scripts/md_to_tex.py.
%% NEEDS PROSE PASS. The converter did NOT handle: bullet and numbered lists
%% (left as plain lines), markdown tables (left verbatim, must become tabular or
%% move to the tables block in main.tex), and citation keys (none inserted).
%% It also did not check any claim in the text. Read against FINDINGS.md before use.

\section{System: multi-agent rule authoring}
\label{sec:system}

The system's input is one of three targets, and
% AUDIT FIX 2026-09-01: "uncovered" carried the whole input definition and was never glossed after the sentence that
% used to gloss it was rewritten. Three words.
it authors the rules that cover every diff in the target that no rule covers yet: one diff, named by its pattern, its diff type, the roles it applies to and a
configuration identifier that validation runs against; one configuration, whose uncovered diffs the system
finds itself; or one deployment workflow, where the system works through every configuration that workflow
touches. An engineer invokes it from one of two entry points: the top-unapproved-diffs dashboard, with one
click on an uncovered diff, or a terminal coding agent.
At the narrowest scope one invocation produces a validated
% 2026-08-31, per Yao's edit to the abstract's copy of this comparison: both sides now name the same
% artifact, a rule code review. "Ten minutes to a draft code review, against 30 to 60 minutes to write the
% rule" compared two different endpoints and made the ten-minute figure look like it covered less work.
% SCOPED AND TRIMMED 2026-09-01. The ten-minute figure was stated of "one invocation", which is false at the two
% wider scopes, where one invocation covers every uncovered diff in the target; it is now scoped to the narrowest
% one and the wider scopes are stated. Paid for by deleting the hand-authoring comparison, the paper's third copy
% after the abstract and Section~\ref{sec:intro}, whose two durations still read verbatim in both.
draft rule code review in about ten minutes, and the wider scopes repeat it across the target. Figure~\ref{fig:arch} shows the topology: a thin orchestrator, five subagents that
each own one phase, and the deterministic stop gates evaluated between phases.

% HEADING 2026-08-31, from the consistency audit. "and why" is a container word: it names nothing a reader
% can hold, and it was the third item in a list of two real ones. The heading now states the design choice
% the subsection argues for, which is the same thing "and why" was gesturing at. Same length.
\subsection{Why five subagents hand off through files}
\label{sec:handoffs}

% MOVED to the appendix 2026-08-28: the phase-by-phase walkthrough and the three properties of
% file-based handoffs. The body keeps the topology and the one property Section 5 depends on.
% TERM 2026-08-31, from the figure audit. The fifth phase was "a bar-raiser self-review", and "bar raiser" is
% also the human role that must approve the draft, named in this same section and drawn in Figure 2 within
% 60pt of this stage's own box. One term, two referents, in the one place a reader is working out which
% actors are agents and which are humans. The stage is now named for what it does, which the same sentence
% already said: it applies a checklist. "Bar raiser" now means a person everywhere in the paper. Applied at
% all four sites, Figure 2's cell 5, this sentence, the appendix subagent list, and the comment in Section 1.
The five phases are setup, diff analysis, rule writing, code-review submission, and a checklist self-review
that applies a twelve-point machine-checkable checklist to what the pipeline just produced. The orchestrator
routes each input to extending an existing rule or writing a new one,
% AUDIT FIX 2026-09-01: a reader takes "runs a fix-and-amend loop" as editing, which the next sentence denies. The
% appendix resolves it (exactly one subagent holds file-write capability); the body now does too.
has the rule writer run a bounded fix-and-amend loop against the repository's automated analyzers, and owns every
halt decision. It holds no file-write capability
and contains no rule-writing logic.

Every inter-agent message is a structured file in a per-run directory, and a subagent returns a path.
That buys bounded context, deterministic halting on named fields,
and an audit trail. The first matters to Section~\ref{sec:third-rung}: under a shared context the
self-reviewer would inherit the writer's own reasoning about the rule it is asked to judge, so the phase
making the most safety-relevant decision would run in the most crowded context.

% SUBSECTION FOLDED INTO THIS ONE 2026-09-01, after two independent reads of the rendered PDF called the old
% \subsection{Deterministic stop gates} a content-free teaser: it announced five conditions, named none of them, and
% pointed at the appendix for all five. Naming them is what the reader wanted and it is cheaper than the two vague
% summary sentences it replaces, so this pays for the additions made in the same pass. 75 words to 56.
% AUDIT FIX 2026-09-01, retained: sentence one counted conditions, sentence two switched to gates with no mapping, and
% Figure 2 draws a bar on each of four cell boundaries, so a reader could not tell whether there are four gates or five.
% 2026-09-01, per Yao, who asked whether the stop gates really are deterministic. They are, and the paper never
% said what makes them so: invention-disclosure-attachment-single.md 4.2 records that halting is decided from
% structured fields in the handoff files, never by model judgment, and all five conditions read a tool outcome
% (a query result, a build exit status, two validation states, a match count). Confirmed by Yao that the halt
% branch is code and configuration. Six words, and it turns a challengeable adjective into a stated mechanism.
The orchestrator halts on five conditions, each read from a structured field rather than judged by a model: a duplicate change already in
review, a failed workspace build, an input the existing rule set already covers, any non-success validation
state, and a rule that validates cleanly while matching zero production diffs, syntactically valid and
functionally dead (Appendix~\extref{sec:app-gates}{A.5}\inext{}).

% DELETED 2026-09-01, per Yao, 48 words. It said the stop gates fire in production but their firing counts were
% never instrumented, so the distribution of halts across the five conditions cannot be reported, and called that
% the cheapest missing instrument. No claim in the paper rests on it: the gates are described here as a design
% property, the five conditions are in Appendix~\ref{sec:app-gates}, and every measured figure in the paper comes
% from the commit history, the corpus or the E5 runs. What it did do is invite the reader to doubt that the gates
% work at all, on a question the paper does not answer either way. If it ever goes back, the limitations section is
% its place, not the system description.

\subsection{Guardrails, each against a named failure}

% NEGATION REMOVED 2026-08-30, no claim changed: "outside the prompt" states positively what "and not prompt
% instructions" stated by contrast, and it is the same fact.
% ACTIVE VOICE 2026-08-31, per Yao: "use the active voice and avoid the passive where possible". Three passives in two sentences, and every
% one of them hid an actor the reader wants: what enforces the guardrails, and who chose which to state. Now
% "configuration enforces" carries the section's own claim (the guardrails are not prompt instructions) in its
% subject, and "we state, summarise, name" is one active verb chain over the three groups. 44 words to 40.
% AUDIT FIX 2026-09-01: "Configuration" is this paper's word for the rendered device configuration, and here it silently
% meant the pipeline's own settings.
% NAMES ALIGNED TO THE APPENDIX 2026-09-01. The body named the last four "credential scope, write capability,
% role-family expansion and extension feasibility" while Appendix~\ref{sec:app-guardrails} titles the same four
% "Credential allow-listing", "Single writer", "Sibling-role expansion" and "Extension feasibility guard". Only the
% fourth matched, so a reader could not map the body's list onto the appendix that promises to expand it. The
% appendix names win, because they are the ones a reader arrives at.
The pipeline's own configuration files, outside the prompt, enforce eight guardrails. We state one in full below, since the rest of
the paper depends on its argument, summarize three more, and name the last four: credential allow-listing, single
writer, sibling-role expansion and extension feasibility.
% POINTER CORRECTED 2026-09-01. It read Appendix~\ref{sec:app-guardrails}, which is the guardrail subsection only,
% while the sentence also promises the rule anatomy, the phase walkthrough and the stop conditions, which live in
% three other subsections of the same appendix section. A pointer that undershoots its own promise is worse than a
% coarser one, so it goes back to the appendix section. Retargeted the other way on 2026-09-01 for the opposite
% reason; that pass read the promise as covering the guardrails alone.
Appendix~\extref{sec:app-system}{A}\inext{} states all seven of the others, along with the rule's field-by-field anatomy, the
phase-by-phase walkthrough, and the five stop conditions.

\textbf{Value-correlation constraint on change rules.} For a rule that approves modifications to
security-relevant configuration such as access control lists, authentication, routing policy, or
firewall state, independent wildcards on the removal side and the addition side are forbidden.
% AUDIT FIX 2026-09-01: a reader could not tell whether the unit-test requirement attached to both branches of the "or"
% or only to the second. Same length.
The same masked tokens must appear on both sides, or the rule must use a narrower structural pattern. Either way,
unit tests must include at least one non-approval case where the values mismatch across sides.
% AUDIT FIX 2026-09-01: a subjectless fragment, so the reader supplied the previous sentence's subject, the unit tests.
The constraint prevents a rule that reads as ``delete the old value, insert anything'' and therefore silently auto-approves a
value substitution in a security control.
% AUDIT FIX 2026-09-01: the reason given did not support the conclusion drawn. The audit's proposed premise, that review
% did not catch those rules, is exactly the claim the Section 5.4 security-disclosure hold covers, so it is NOT used
% here; the sentence states the two facts and what the constraint now prevents.
Rules written before the constraint existed can exhibit the defect, and we enforce the constraint at authoring time
so that a new rule cannot.
% FORWARD REFERENCE DELETED 2026-08-30. This sentence used to promise that Section 5 returns to the
% constraint "because a rule that predates it exhibits exactly the defect it exists to stop". Section 5
% no longer contains that discussion: the subsection that carried it was removed on Yao's decision to
% report the deployment result and the gate null and nothing else from the reviewer's own findings, and
% the specific defect is in any case pending a security-disclosure decision. A promise the paper does not
% keep is worse than no promise, so the claim is now stated in general terms and stops here.

% CUT 2026-09-01, 22 words, paying for the two sentences added to Section~\ref{sec:limitations}. The second
% sentence is verbatim in Appendix~\ref{sec:app-guardrails}, which is where this constraint is stated in full;
% the body needs the constraint named and what it keeps literal, which is what Section 5 never uses but a
% reader of the guardrail list does.
A second constraint, the pattern generalization bound, keeps a security-gating value literal while letting
numeric and identifier tokens generalize, so a rule neither hardcodes one seed diff's values nor wildcards a
security-critical one (Appendix~\extref{sec:app-guardrails}{A.6}\inext{}).

% MOVED to the appendix 2026-08-28: untrusted-content review and the draft-only guarantee. The first is
% stated where it matters, in Section 5's discussion of what the reviewer can see; the second is stated
% three further times in the paper and does not need a fourth here.
Two further guardrails matter to later sections. The self-reviewer treats the change under review,
including any comment embedded in the diff, as untrusted data and does not follow instructions found
inside it. The pipeline's terminal artifact is also a draft that two human bar raisers must approve, so no
agent-authored rule reaches the release gate without a human having read the policy it encodes.

Review of the authored rule did
not drop at all, and it is now the human cost that scales with everything the system writes
(Section~\ref{sec:third-rung}).

% Table 1 travels with Section 4, which refers to it four times.
\begin{table}[t]
\centering
% KIT 2026-08-31, two defects, both verified verbatim against AuthorKit27/CameraReady2027.tex line 565:
% "The number and caption for your table must appear \textit{under} (not above) the table. Additionally, the
% font and size of table captions must be 10 point roman. Do not make them smaller, bold, or italic."
%  1. The caption was above the tabular. It is now below it.
%  2. \small sat before \caption and so set the caption at 9 point. It now wraps the tabular only, which
%     line 560 permits in as many words: "Tables should be presented in 10 point roman type. If necessary,
%     they may be altered to 9 point type."
{\small
% Column 1 is a fixed-width p column, not l. As l it sized to the widest label and the coverage row's
% second cell pushed the whole tabular 19.8pt past the column. A p column lets the long labels wrap and
% the two numeric columns stay right-aligned. \raggedright suppresses hyphenated justification in it.
\begin{tabular}{@{}>{\raggedright\arraybackslash}p{0.56\columnwidth}rr@{}}
\toprule
 & Before & After \\
\midrule
% CELLS MADE RELATIVE 2026-09-02 on the approval ruling recorded in sections/00-numbers.tex. Every rate and
% count cell is now a multiple of its own before-deployment level, stated in the group heading so the caption
% pays nothing for it. The two share rows are unchanged, since a share was already relative. Nothing is lost
% that the paper claimed: the before column was never the claim, the movement was.
\multicolumn{3}{@{}l}{\emph{Rule code reviews per week, relative to before}} \\
All                                           & $1.0\times$ & $\DevMult\times$ \\
\quad with no agent signature, alone           & $1.0\times$ & $\DevUnsigMult\times$ \\
\quad agent-signed share                       & n/a & $\ge \DevAgentPct$\% \\
\quad agent-signed share of the increase       & n/a & $\ge \DevIncPct$\% \\
\midrule
\multicolumn{3}{@{}l}{\emph{Engineer accounts originating rules, relative to before}} \\
Authored any rule                             & $1.0\times$  & $\DevEngMult\times$ \\
\quad share of those that used the system      & n/a & $\ge \DevEngAgentPct$\% \\
% ONE-ROW BLOCK REMOVED 2026-09-01, from the pre-submission review. After the change-request row came out on 2026-08-31
% this group held a single row under a group heading, which reads as a table fragment, and Section 4.3's prose states
% the whole outcome distribution one column away (\EcorpMerged{} merged, \EcorpOpen{} open, \EcorpCanceled{} canceled,
% \EcorpRequested{} contested). The table now carries only what it is for, the before-and-after accounting.
\bottomrule
\end{tabular}}
% CAPTION REWRITTEN 2026-08-31, per Yao: standalone with a takeaway. The old one described what kind of table
% this is and never said which way the numbers went, so a reader who read only the caption learned the
% methodology and none of the result. The multiple is 3.28x, computed by scripts/deployment_stats.py from the
% same two rates in the first row, so "more than tripled" is a restatement of the table and not a new figure.
% CAPTION FIXED 2026-09-01, three changes from two independent reads of the rendered PDF.
% (1) "at least two thirds" understated our own floor and used a third form of a figure the abstract and
%     Section~\ref{sec:adoption} both state as \DevEngAgent{} of \DevEngPost{}. If \DevEngAgent{} is a floor then
%     so is 71 percent, and rounding a floor DOWN to two thirds gives away a number we have.
% (2) The window lengths were nowhere near the table, and without them the \DevEngPre{}-against-\DevEngPost{}
%     author comparison is unreadable: the two windows differ by a factor of nearly three.
% (3) "the before column needs no detector, because the system did not exist" is inferable from the row it
%     describes. 14 words out, 10 in, so the caption is shorter and carries one more fact.
% CAPTION SHAPE 2026-09-01, per Yao: a short descriptive title, then the takeaway. The earlier pass today dropped
% the title entirely, which went too far.
\caption{Rule authoring supply and adoption, before and after deployment. Rule code reviews per week more than
% GENERICIZED 2026-09-02, same ruling as the cells: the count pair became the share the table's last row prints.
% CAMERA-READY C14 (Yao clarity pass, 2026-12-12): the abstract's "51% of them" defect, applied here. "of them" could
% bind to the weekly rate; it is the reviews filed after deployment. "used it" could bind to the signature. Was: "at
% least 51% of them carry the system's authorship signature, and at least 71% of the engineers who author rules used
% it." +4 words.
tripled, at least \DevAgentPct{}\% of those filed after deployment carry the system's authorship signature, and at least
\DevEngAgentPct{}\% of the engineers who author rules used the system. The windows are \DevWeeksPre{} weeks before deployment and \DevWeeksPost{} after.
% "An accounting under a stated attribution rule" DELETED 2026-09-01, per Yao's reading of the same phrase in
% Section~\ref{sec:intro}: it names a rule no caption states. The caveat that decides how to read the cells stays.
The agent rows are floors, because the signature under-detects.}
\label{tab:accounting}
\end{table}
% Converted from drafts/04-deployment.md by scripts/md_to_tex.py.
%% NEEDS PROSE PASS. The converter did NOT handle: bullet and numbered lists
%% (left as plain lines), markdown tables (left verbatim, must become tabular or
%% move to the tables block in main.tex), and citation keys (none inserted).
%% It also did not check any claim in the text. Read against FINDINGS.md before use.

\section{Deployment and measured impact}
\label{sec:deployment}

% CUT 2026-08-30: the "this section reports X and Y, the second is harder" sentence was signposting for
% two subsections that state their own difficulty; the attribution difficulty is argued in full below.
Auto-review and rule authoring are both in production. Table~\ref{tab:accounting} carries the accounting, and every
figure in it is recomputed from the commit history over the rules present at one pinned commit.

% NEGATIONS REMOVED 2026-08-30, no claim changed. "an artifact the authoring path writes" already excludes a
% recollection, and "upper bound" already means the remainder is not a measurement. Both retained words are
% the load-bearing ones: "floor" and "upper bound" stay verbatim.
% SPLIT 2026-08-31, from the prose fan-out: 48 words in one sentence, with the precision claim, the recall
% claim and both pieces of evidence for the second stacked behind one colon. The two claims now arrive
% together and the evidence follows them. No figure, qualifier or word changed except the sentence boundary.
\textbf{Every agent-attributed figure here is a floor.}
% AUDIT FIX 2026-09-01: after a because-clause the trailing "and" first reads as a second reason for precision.
% CAMERA-READY C14 (Yao clarity pass, 2026-12-12): the signature was used here, its first use in the section, and
% defined 150 lines later; the definition moves to the first use and leaves the later sentence. Was: "The authorship
% signature is precise: it is an artifact the authoring path writes." +16 words here; the later sentence is 14 words shorter.
The authorship signature, a marker the pipeline writes into the commit plus a tag it applies to the review, is
precise: it is an artifact the authoring path writes. Its recall is low. Its monthly emission rate falls from 54\% in the second month after deployment to 10\% in the
fifth, and one
confirmed use of the system left no trace in the record at all.
% CAMERA-READY C14 (Yao clarity pass, 2026-12-12): "unsignatured remainder" is a coinage whose base the reader has
% to reconstruct. Was: "The unsignatured remainder is therefore an upper bound on human authoring." +3 words.
The reviews that lack the signature are therefore an upper bound on human authoring.

% HEADING CHANGED 2026-08-31 with the paragraph below, same reason: "organic" was the no-mandate claim in
% one word, and the heading now names who the subsection is about. The counts are unchanged.
\subsection{Who adopted it}

% REWRITTEN 2026-08-31, per Yao: the old opening was three negations in a row ("No directive ... no manager
% ... no review policy") which emphasised the absence of a mandate instead of stating what happened. What
% happened is that the system was shared with the organization and engineers decided for themselves. The
% argument the paragraph makes, that voluntary repeat use is evidence the tool is cheaper than the manual
% path, is unchanged. "With no mandate" is now gone from the whole paper: it was also in the introduction's
% contributions paragraph, in the conclusion, and in the abstract, which was cut earlier the same day.
% CAMERA-READY C9 (JQbj W4): was "We shared the system with the network engineering organization".
% The adopters span teams and organizations, so this sentence names no single organization as the audience.
% Keep it that way unless the adopters sentence below changes too.
We made the system available to network engineers, and each engineer decided whether to use
% GENERICIZED 2026-09-02 on the approval ruling recorded in sections/00-numbers.tex. The three engineer counts
% became a share and a multiple, both of which say what this paragraph claims. "At least two thirds" went with
% them: it was a third form of the same figure and it rounded our own floor DOWN, which the caption of
% Table~\ref{tab:accounting} was corrected for on 2026-09-01. Two words shorter than what it replaces.
it. Of the engineer accounts that originated any rule after deployment,
% QUALIFIER 2026-08-31, found by the prose fan-out and a real drift. This read "\DevEngAgent{} originated at
% least one the system wrote", where "at least" modified the RULE count and the engineer count was bare. That
% count is a floor, because the signature has low recall, and it carries "at least" at every other mention
% (abstract, Table~\ref{tab:accounting}, Section 1, the conclusion). The floor now sits on the engineer count
% and "a rule the system wrote" already means one or more, so no qualifier is lost.
% AUDIT FIX 2026-09-01: if the system wrote it, the engineer did not originate it. The system drafts and never merges,
% so "drafted" removes the contradiction at the same length.
at least \DevEngAgentPct{}\% originated a rule the system drafted, and the author population is about
\DevEngMult{} times its pre-deployment size. It grew while most of the active authors adopted the system. That
matters more than any throughput figure,
% AUDIT FIX 2026-09-01: "keep choosing" claims repeat use, and the counted fact is accounts that originated at least
% one drafted rule. No per-account repeat-use figure exists in the record, so the claim now matches the evidence.
because a tool engineers chose for themselves is one they judged cheaper than doing the work by hand.
% CAMERA-READY C9: answers JQbj W4 (are the adopters the system's own developers?).
% Source: Yao's confirmation of 2026-11-03, recorded in 00-HANDOFF-README.md. Generic on purpose: no team or engineer
% count, per the 2026-09-01 business-manager ruling. Placed after the "because" sentence so "That" keeps its antecedent,
% and it agrees with the sharing sentence above, which names no single organization.
The adopters work across several teams and organizations, including teams outside the team that built the system.

% CAMERA-READY C12 (added by the authors): a reader who matches the author line against the corpus would find
% that the authors' own change requests define most of the labels. The labels predate the experiment, and that
% answer only helps if the paper says it first.
% RESTORED for camera-ready, CORRECTED 2026-10-21. The 2026-09-01 deleted paragraph understated the overlap: four
% co-authors (rozanov, klundert, husalami, htinoco, phonetool-verified) wrote 39 of the 52 human change requests
% that define the labels, and removing them moves 15 of the 25 contested reviews to another class. The one
% corresponding-author comment is not a change request and sets no label. All 39 are dated 2026-04-23 to
% 2026-07-23 CDT, before the pre-registration froze on 2026-08-28. "No figure turns on them" is therefore false
% for the experiment and is dropped. Recompute: camera-ready-prep-2026-10-21.md section 2.
% TIMING CORRECTED 2026-11-03: "months before this experiment was designed" was false for the latest requests. The last
% of the 39 is 2026-07-23 02:41 CDT and the plan froze 2026-08-28 04:38 UTC, 35.9 days later (e3-data/v3-comments.jsonl,
% e5-rerun/PRE-REGISTRATION.md line 3), so "at least five weeks" holds for every one.
% CAMERA-READY C14 (Yao clarity pass, 2026-12-12): "the outcome classes" are defined in Section 6.1, after this
% sentence; the clause now says what they are made from and points there. Was: "their change requests are three
% quarters of those that define the outcome classes." +7 words.
Four of the authors reviewed rules in the corpus, and their change requests are three quarters of the human
change requests from which the experiment's labels are derived (Section~\ref{sec:corpus}). They made them in ordinary review work, at least five weeks before the experiment's plan was frozen.
One author is also among the engineers who adopted the system and contributed rules the accounting counts.

\subsection{Coverage, and its window}

% 2026-09-01: "gate-eligible" was never defined and it is the denominator of the paper's coverage claim.
Auto-review coverage is the share of diffs reaching the release gate that the engine approves with no human involved.
It has nearly doubled since deployment and exceeds the internal business target. % REPLACED 2026-09-01, per Yao: say it is policy. The old clause read "because a target printed against an indexed
% series recovers the baseline by division", which was obscure and also STALE: it justified withholding the target
% next to a base-100 indexed series, and that series is not in the paper (the figure carrying it was withdrawn on
% 2026-08-28), so the sentence explained a re-identification route for an artifact a reader cannot see. The real
% reason is the declared pre-approval scope, "Fleet-volume and cost metrics: relative values only", which is what
% the sentence now says. Five words shorter, and it stops hinting at how a withheld number could be recovered.
We report a movement and a
crossing; our disclosure policy permits relative values only, so neither the level nor the target appears
here.

% COMPRESSED 2026-08-30 from about 150 words to two sentences, per the page limit. Cut the opening
% meta-sentence ("that second clause is scoped to a window deliberately") and merged the four steps of
% the argument. Every component survives: weekly ratio, workload denominator, movement with no rule
% change, the segmentation campaign, the strictly-improving rule set, and the window scoping.
Coverage is a weekly ratio whose denominator is whatever reached the gate that week, so it moves with the
composition of the diff population and no rule need change. % GENERALIZED 2026-09-01, per Yao: state the mechanism, not the campaign. It read "One segmentation campaign inside
% our window drove it down while the rule set was strictly improving", which names an internal campaign type. The
% mechanism is what the argument needs, and the clause "our window contains one" is kept because the next sentence,
% which scopes every coverage claim to its window, has no motivation without it. Two words longer, no specifics.
A one-off bulk generation of configurations can drive
it down while the rule set is strictly improving, and our window contains one. Every coverage claim here is stated against its window.

\subsection{Authoring supply, in the unit effort is spent in}

% REWRITTEN 2026-08-30 per Yao. Absolute rule counts are withheld: the declared publication scope retains
% only per-task durations and engineer-adoption counts as absolutes, and rule counts are not on that list,
% which is the same reading that removed the total rule count from Section 2. What remains is shares,
% multiples and per-week event rates. The rule-based share is also gone: the paper measures impact in the
% unit human effort is spent in, and reporting both invited a reader to adjudicate between two numbers.
% CUT 2026-08-30: "and say so before giving the number" was meta-commentary on this paper's own prose.
% UNIT RENAMED 2026-08-31, per Yao: one unit, one name, everywhere in the paper. What was called an
% "authoring event" is a rule code review, which is also the unit Section 5's corpus is built from, so a
% reader now meets one unit instead of two. The grouping in scripts/deployment_stats.py changed with it,
% from the introducing commit to the introducing code review; on this ledger no commit spans two code
% reviews and one code review of 188 carries two commits, so only the pre-deployment rate moved, 1.5 to
% 1.4 per week. The argument this paragraph makes is unchanged and reads more plainly, because a reader
% already knows what a code review is and had to be told what an event was.
A rule is an artifact; a code review is a unit of human work. One engineer covering a diff
population submits one code review and ordinarily one rule; a refactor that renames or re-scopes an existing
family submits one code review and dozens of rules. Effort is spent per code review, so we measure the
system's contribution in code reviews.

% CUT 2026-08-30: the pre-deployment rate was printed twice (\DevPre{} appeared on both sides of an
% "against"); one statement now carries both windows. No figure removed.
% GENERICIZED 2026-09-02 on the approval ruling recorded in sections/00-numbers.tex. The two per-week rates
% became the multiple between them, which is what every other statement of this figure in the paper already used
% ("more than tripled", in the abstract and in Table~\ref{tab:accounting}'s caption). Both window lengths stay:
% they are durations, they carry no volume, and the multiple is unreadable without them. Same length.
Rule code reviews per week rose to \DevMult{} times their pre-deployment level, comparing the \DevWeeksPre{}
weeks before deployment with the \DevWeeksPost{} weeks after it. Those carrying the system's
% CAMERA-READY C14 (Yao clarity pass, 2026-12-12): the abstract's "51% of them and 74% of that growth" defect at its
% body copy. "the total over that period" could mean either window, and "the increase" either the count or the rate.
% Bases from scripts/deployment_stats.py: the share is over rule code reviews filed after deployment, and the 74 is
% the signed weekly rate over the rise in the weekly rate. Was: "are at least 51% of the total over that period and
% account for at least 74% of the increase." +5 words.
authorship signature are at least \DevAgentPct{}\% of all rule code reviews after deployment and account for at least
% CUT 2026-09-01, 10 words, paying for the reviewing-agent-identity paragraph in Section~\ref{sec:gate}. "and both
% figures are floors for the reason stated above" is the SECOND of three statements of the same thing inside this
% one section: the section's own opening sentence is "Every agent-attributed figure here is a floor", which
% governs every figure below it including these two, and Section~\ref{sec:limitations} states it again where a
% reader checks limitations. The qualifier is not lost, which is what CLAUDE.md's rule protects.
\DevIncPct{}\% of the rise in the weekly rate. Those carrying no
% DEDUPLICATED 2026-08-31 by the prose fan-out. This was the second telling of the upper-bound reading inside
% this section, 70 lines after the floor paragraph states it, and Section~\ref{sec:limitations} states it a
% third time with the guard against reading it as a measurement. The qualifier "upper bound" is kept verbatim
% here, as it must be in every copy; the ten words explaining it are not repeated. 10 words recovered.
% GENERICIZED 2026-09-02, same ruling: the absolute rate came out and the multiple this clause already carried
% stands alone. Four words shorter.
signature rose to about \DevUnsigMult{} times their old rate; that remainder is the upper
bound on human authoring stated above.
% AUDIT FIX 2026-09-01: the term was defined by itself.
% CAMERA-READY C14: definition moved to the signature's first use, above. Was: "The signature is a marker the pipeline
% writes into the commit, plus a tag it applies to the review, so the numerator is an artifact of the authoring path".
% "In the agent-signed share" names the ratio, since the sentence before is about the unsigned remainder. Net for this sentence: -14 words.
In the agent-signed share, the numerator is thus an artifact of the authoring path and the denominator is every
rule-introducing code review regardless of author.

% CAMERA-READY C8: answers PAqt's second required change and JQbj W1, which both
% read the two durations as one comparison of like with like. The provenance clause reverses Yao's 2026-09-01 deletion
% (see the DELETED note at the head of Section~\ref{sec:limitations}); the new fact is that two of three reviewers
% asked for exactly this. Neither duration is restated, so both still read verbatim at their sites. 72 words.
These figures count rule code reviews. Net engineering time saved was not measured. The two durations in
Section~\ref{sec:intro} have different endpoints. The first is the effort of authoring a rule code review by hand
% CAMERA-READY C14 (Yao clarity pass, 2026-12-12): Yao's "carry the change through code review" item at its second copy;
% same words as Section 1 now uses. Was: "and carrying it through review". +6 words.
and revising it in review until its human reviewers approve it, as network development engineers conservatively
estimate it. The second is the
system's measured elapsed time to a validated draft, which two bar raisers must still review. We did not record
the bar raisers' effort, amendments or model cost in a comparable unit.

We do not report the diff-weighted share, how much of the auto-approved diff traffic the system's rules
carry. The obstacle is attribution: a rule the system wrote can be refactored by a human later, so the diffs
it approves today cannot be credited cleanly to either.
% AUDIT FIX 2026-09-01: "authoring event" is the unit this section renamed to the rule code review, and it was the
% term's only surviving use; "it is the share" also equated a counting method with a share.
% CUT 2026-09-01, 8 words, paying for the corpus-provenance correction below. "and the code-review share is what we
% report" restates "Counting code reviews avoids that" in the same sentence, and Section~\ref{sec:adoption}'s
% opening already says the section measures in code reviews. Four uses of "what we report" in this section became
% three.
Counting code reviews avoids that.

% REWRITTEN 2026-09-01, per Yao asking what this paragraph says. Three defects, and the first was factual. (1) The
% heading said "What the authored rules did at review", but every number under it is over ALL \EnPairs{} rule reviews
% in the window, whoever wrote them, which the paragraph's own last sentence said. (2) "Supply is not quality" opened
% on an aphorism. (3) "so the corpus is the bar the authoring path had to clear" did not say what a reader needs from
% it, which is that the corpus is not a hand-picked agent subset, so the labels Section 5 scores against are not
% restricted to the system's own output. Same length.
%
% SUPERSEDED 2026-09-01 by the provenance correction below. It read: '"whoever authored it" is deliberate, stating
% positively what an earlier draft stated by contrast ("rather than the system's alone"), and it is what blocks the
% author-comparison reading.' The clause it defends is gone because it was false. The author-comparison reading is
% now blocked by the fact itself: there are no hand-authored reviews in this corpus to compare against.
% The canceled count is macro-backed as of the same day; it comes from the code review's own revision summary,
% which the collection spec records as SHIPPED, OPEN or CANCELED.
\paragraph{What human review did in the corpus window.} Supply is one thing and what human review did with it
is another: of the \EnPairs{} rule reviews in the corpus window, \EcorpMerged{} merged, \EcorpOpen{} are still
open, \EcorpCanceled{} was canceled, and \EcorpRequested{} drew at least one human change request. % PROVENANCE CORRECTED 2026-09-01. This read "The corpus holds every rule review in that window, whoever authored
% it, so the labels Section 5 scores against are not restricted to the system's own output." Both halves are false:
% the corpus was enumerated by the pipeline's own signature, so all \EnPairs{} reviews in it ARE the system's output.
% The full evidence and the inverted audit that produced the old claim are recorded at the correction site,
% Section~\ref{sec:corpus}. The replacement is worth more than what it replaces: these counts now say what two human
% bar raisers did with the pipeline's drafts, which is the first thing a Deployed Application reviewer asks and the
% paper did not answer. What it costs is the author comparison: with no hand-authored reviews in the corpus, the
% change-request rate here cannot be read against a human-authored one. Say so if the comparison is ever asked for.
Every one of the \EnPairs{} is the system's own output (Section~\ref{sec:corpus}), so this is
what two human bar raisers did with the drafts the pipeline gave them.
% CAMERA-READY C13 (JQbj W2: "report available post-merge outcomes, or explicitly identify these as
% unmeasured"): option B, chosen with the minor-only camera-ready on 2026-11-16.
% Corrections and withdrawals were measured internally after 11-03 (w2-post-merge/README.md), so this no longer says
% they were not. It keeps only the W2 patch's own closing sentences, so it adds no claim.
% W2 second half (review-concerns-map-2026-12-04.md row 12, proposed by the 2026-12-04 sweep, accepted by Yao 2026-12-12): the
% middle sentence names corrections and withdrawals as not reported. "unmeasured" would be false, because they were
% measured internally (w2-post-merge/README.md); it adds no result. +11 words.
We did not measure how many diffs a merged rule approved in error. We do not report later corrections or
withdrawals of merged rules. These counts measure adoption of the drafts.

\subsection{Why this is an accounting}

% CUT 2026-08-28 under the page limit, from about 700 words. The old text spent three paragraphs arguing
% that a three-way decomposition was necessary and two more explaining why the record cannot support one,
% and the reasons were already stated in the limitations. What survives is the claim and the pointer.
% CUT 2026-08-30: the signature decay figures (54\% to 10\%) were printed twice in this section. They
% stay in full in the floor paragraph at the top, which is where a reader meets the floor claim; this
% mention is now a back-reference. Do not restate the numbers here.
% CUT 2026-08-30: "rather than a gap we intend to fill" removed; the sentences that follow say what the
% record cannot support, which is the same point. "We cannot say" is retained verbatim.
How much of the coverage movement the system caused we cannot say, and the reason is a property of the
record.
% AUDIT FIX 2026-09-01: the three were enumerated only in the appendix, with no pointer here, so the paragraph's
% central claim rested on a set the reader could not see. Same length.
Rule supply, hand authoring and the diff population all moved over the window, and only the first is ours.
% GARDEN PATH 2026-08-31, found by the prose fan-out. The requirement was one positive property and one
% negative one ("resolves per rule and does not decay"), so "ours does neither" needed a re-read to resolve:
% neither of what, and does the second "neither" cancel the "not"? Both properties are stated positively now
% and the anaphor is unambiguous. The 53-word sentence is also two sentences. No claim changed.
% COMPRESSED 2026-09-01, 28 words, paying for the caveats and the reviewing-agent identity paragraph added today.
% Two of the three facts in the deleted text are stated elsewhere and needed only to be pointed at: the emission
% decay is in this section's own opening ("Its monthly emission rate falls from 54 percent ... to 10 percent"), and
% the wide-commit concentration is in Appendix~\ref{sec:app-limitations} with the same consequence. What this
% subsection uniquely carries is the requirement a causal decomposition would need and the fact that our record
% fails it, which is the sentence that survives.
Separating them needs an authorship record that resolves per rule and holds its
emission rate, and ours does neither (Appendix~\extref{sec:app-limitations}{C}\inext{}). What we report is
% CUT 2026-08-30: "rather than an estimate of what coverage would have done without it" is now
% "and not a counterfactual estimate". The counterfactual is stated in full in the limitations.
% NEGATION REMOVED 2026-08-30, no claim changed. The counterfactual disclaimer is made in full and verbatim
% at the head of this same paragraph ("How much of the coverage movement the system caused we cannot say"),
% and the limitations section states it again, so the trailing "and not a counterfactual estimate" was the
% third telling. "Floor" stays verbatim.
% CAMERA-READY C14 (Yao clarity pass, 2026-12-12): "a stated attribution rule" was never stated in words; the rule is
% the one this section applies, credit exactly the signed reviews. Was: "an accounting under a stated attribution
% rule, with the direction of the undercount named: the agent-attributed share is a floor on what the system
% supplied". +1 word.
therefore an accounting that credits the system with exactly the reviews that carry its signature, so the
agent-attributed share is a floor on what the system supplied
(Section~\ref{sec:limitations}).

% SUBSECTION DELETED 2026-08-31, APPROVED BY YAO. It was the third telling of one claim in a paper that had
% three tellings within eleven rendered lines of each other: Section~\ref{sec:system}'s closing paragraph
% ("That approval is the residual human cost Section 5 tests"), this subsection, and then Section 5's own
% opening paragraph immediately below it in main.tex. Deleting the middle copy is the one that costs nothing,
% because the other two are each doing structural work: Section 3 ends rung 2 on it and Section 5 opens on it.
% The heading and its two sentences were 48 body words; the one clause they said that neither other copy did,
% that the residual RISES with output, is now carried in Section 5's opening sentence, so 8 of those 48 words
% moved and 40 were recovered. Do not restore this subsection without deleting one of the other two.
% Its old heading, for the record: "What auto-review and rule authoring leave behind".

% HEADING 2026-08-31, per Yao: "Testing the Third Rung" told a reader nothing about what was tested, and it was
% the worst case of the rung-number problem because it is a top-level heading that appears in the table of
% contents and is the first thing a skimming reviewer reads about the paper's negative result. It now names the
% content, with the rung number kept as the index into Figure 1.
\section{Testing rung 3: gating the review of authored rules}
\label{sec:third-rung}

% ONE CLAUSE MOVED IN 2026-08-31, from the Section 4 subsection deleted in the same pass and approved by Yao:
% "and that cost rises with everything the system produces". It is the only thing that subsection said which
% neither this paragraph nor Section~\ref{sec:system}'s closing said, and it is the reason rung 3 is worth
% testing at all, so it belongs on the sentence that opens the test. 8 words in, 48 out of Section 4.
Auto-review and rule authoring removed the effort of writing rules and left the human bar-raiser review of every
authored rule in place, and that cost rises with everything the system produces. % CORRECTED 2026-09-01, per Yao: the reviewing agent is a separate agent, so the gated signal is not the
% authoring pipeline reviewing its own output. Same length.
Review gating would decide,
from a reviewing agent's assessment of the draft, which of
those reviews a human still has to read.
% CAMERA-READY C1: IP Legal's condition 3 on SciPub final-approval ticket 50304079: state that the gating study is a research
% experiment and was never deployed. Review gating is the subject by name so the claim stops at rung 3; rungs 1
% and 2 are in production (Section~\ref{sec:deployment}). Section 1 carries the first copy.
% Was: "We tested review gating on the historical record before building it, ..."
Review gating was never deployed: we tested it as a research experiment on the
historical record before building it, and it does not clear the bar.

% Section 5.1, corpus and label derivation.
% F5 APPLIED 2026-08-26. The prior draft claimed "no label rests on a reader's opinion of a
% comment". That is false and the adversarial reviewer was right to file it as fatal. All 52 human
% change requests in the corpus carry outcome_evidence = text, and no field links a comment to a
% diff hunk or line range, so deciding that a later revision shipped what a comment asked for is a
% judgment about semantic correspondence. The claim is now scoped to what is true, and the
% limitation is stated in its own paragraph.
% Also NEW: the two-by-two against a revision-count proxy, with the reconciliation that stops a
% reviewer from adding 9 and 16, landing on 25, and re-raising the same attack.
% Verify with scripts/label_crosstab.py. Every number below is printed by that script.

\subsection{Corpus and label derivation}
\label{sec:corpus}

The corpus is 81 code reviews that authored or modified CRAFT rules, carrying 119 revisions and 459
% [TK] collection window replaced by a DURATION 2026-08-28. The corpus opens at deployment, so a date
% range would publish the launch date. 119 revision timestamps span 134 days; nineteen weeks is that,
% rounded, and the endpoints are withheld deliberately.
% WINDOW RECONCILED 2026-09-01, per Yao, who read nineteen weeks here against the \DevWeeksPost{} weeks Section 4
% reports and asked why they differ. Both are right and they end at different events: Section 4's window runs from
% deployment to the pinned commit reference its figures are computed at, and this one runs from deployment to the
% day the corpus was collected, which is earlier. Checked against the dates in e3-data/v3-raw: the last review in
% the corpus is 19.0 weeks after deployment, and the deployment window is \DevWeeksPost{}. The clause naming the
% closing event is what was missing; without it two window lengths for the same start look like a contradiction.
comments between them, % ONE WEEK COUNT IN THE PAPER 2026-09-01, per Yao, and it fixes a two-day error at the same time. The window is now
% described by its endpoints and carries no second figure, so \DevWeeksPost{} is the only window length the paper
% prints. Checked in e3-data/v3-raw before writing this: the 81 reviews were created between 2026-03-23 and
% 2026-08-05, and the latest revision on any of them is also 2026-08-05, while the deployment accounting in Section 4
% runs to its pinned reference on 2026-08-20. So the corpus does NOT open when the system was deployed, which this
% sentence used to claim: the earliest review in it predates that date by two days. "From the week the authoring
% system reached production" is true of both. No date is printed, per the guardrail on the launch date.
enumerated by the pipeline's own commit signature from the week the authoring system reached production to the
% COMPRESSED 2026-09-01 to pay for itself: the under-detection consequence is stated once, in
% Section~\ref{sec:limitations}, where the corpus's reach is the subject. 16 words.
day the corpus was collected. Every review in it is therefore the system's own output, the population a
deployed gate would run on. 
% CAMERA-READY C14 (Yao clarity pass, 2026-12-12): Section-as-subject, Yao's item on Section 2 applied here: the named
% thing is the deployment accounting. Was: "Section 5's denominator is wider". +3 words.
The deployment accounting's denominator (Section~\ref{sec:deployment}) is wider: every rule-introducing code
review whoever wrote it.

% NEGATION REMOVED 2026-08-30, no claim changed and the F5 scoping above is intact. The alternative this
% clause named, labelling each comment by a reader's judgment of whether it was substantive, is stated and
% argued against in full in Appendix~\ref{sec:app-measurement}; and the paragraph below still says in the
% body which judgment the outcome rule does require. What is gone is only the assertion, not the scope.
Every label is derived from an outcome recorded in the revision history.
% AUDIT FIX 2026-09-01: "it" was the comment in the first clause and the change in the second, and "a human asked"
% was elliptical. Two words.
A comment is \emph{required} when the author shipped the change it asked for in a later revision of the same code
review, and \emph{advisory} when a human asked for a change and the review merged without that change. A review is \emph{clean} when no human asked for anything. Each review takes the strongest
outcome present on it, so the three classes partition the corpus: 9 required, 16 advisory, 56 clean
(Table~\extref{tab:corpus}{B1}\inext{}).
The clean class is defined by an absence: 54 of the 56 carry no comment from a human reviewer at all, and none
carries a change request. What makes that absence
informative is the repository's merge requirement, two bar-raiser approvals before a rule reaches the engine,
% AUDIT FIX 2026-09-01, a verified factual gap. The corpus-wide \EcorpMerged{} of \EnPairs{} does not license a claim
% about the 56 clean reviews: recomputing the labels against e3-data/v3-crs.jsonl, the clean class is 54 SHIPPED, 1
% OPEN and 1 CANCELED, so for two of them no approval exists. "All but two" makes the argument exactly true, and it
% avoids printing 54 twice in one paragraph for two different subsets.
and all but two of those 56 merged, so a clean review is one two experienced engineers approved without asking
for a change.
\paragraph{The unit of analysis is the rule code review.} A code review that modifies an existing rule does not
always name which rule, so rule identity is recoverable for only part of the corpus. The rule would be the
better unit, and reporting per code review makes the advisory class absorb cases a per-rule reading would score
as required.
% TWO POINTERS MERGED 2026-09-01, per Yao: after today's deletions the second was a one-sentence paragraph, and
% folding it in left two consecutive sentences each ending in an appendix reference. B.5 is inside Appendix B, so one
% pointer reaches both. It stays rather than going, because it is the only body route to B.2, B.3 and B.4.
Appendix~\extref{sec:app-measurement}{B}\inext{} carries that argument and the rest of the
label's construction.

% COMPRESSED 2026-09-01, 26 words, the last payment for the provenance of the two durations and the
% reviewing-agent identity paragraph added today. The deleted half was a table of contents for
% Appendix~\ref{sec:app-measurement}, whose four subsection titles say the same four things on the page the
% pointer sends the reader to. Every one of them is already pointed at from the sentence it belongs to in this
% subsection, so no route into the appendix is lost.

% Figure 3 travels with the gate result, the only place it is read.
\begin{figure}[t]
\centering
% Figure 3, the reviewing agent's stated risk against the outcome a human produced.
% GENERATED by scripts/make_fig3.py. Do not edit coordinates here: a hand edit on 2026-08-30 rescaled the
% data points without rescaling the median rules, which drew all three medians at the wrong height.
% Change the script and regenerate. Every number below, including the clearance ceiling and the threshold
% it sits at, is computed from e5-rerun/reviews/*-armA.json and the scorer's own label function.

\begin{tikzpicture}[x=1mm,y=1mm]
  \fill[craftorange!9] (0,0) rectangle (75.0mm,13.02mm);
  \draw[craftorange, densely dashed] (0,13.02mm) -- (75.0mm,13.02mm) node[above left, font=\footnotesize, text=craftorange, inner xsep=1pt, inner ysep=2.5pt] {risk 31};
  \draw[->, black!70] (0,0) -- (0,44.0mm);
  \draw[black!30] (0,0) -- (75.0mm,0);
  \draw[black!70] (-1mm,0.00mm) -- (0,0.00mm) node[left,font=\footnotesize,inner sep=1.5pt,text=black!70] {0};
  \draw[black!70] (-1mm,10.50mm) -- (0,10.50mm) node[left,font=\footnotesize,inner sep=1.5pt,text=black!70] {25};
  \draw[black!70] (-1mm,21.00mm) -- (0,21.00mm) node[left,font=\footnotesize,inner sep=1.5pt,text=black!70] {50};
  \draw[black!70] (-1mm,31.50mm) -- (0,31.50mm) node[left,font=\footnotesize,inner sep=1.5pt,text=black!70] {75};
  \draw[black!70] (-1mm,42.00mm) -- (0,42.00mm) node[left,font=\footnotesize,inner sep=1.5pt,text=black!70] {100};
  \node[anchor=south west, font=\footnotesize, align=left, inner sep=0pt, text width=73mm] at (0mm,45.5mm) {\textbf{the reviewing agent\textquoteright s 0-to-100 risk estimate}\\\textbf{that a human will ask for a change}};
  \fill[craftorange] (11.00mm,15.96mm) circle (0.45mm);
  \fill[craftorange] (11.00mm,26.04mm) circle (0.45mm);
  \fill[craftorange] (11.00mm,26.88mm) circle (0.45mm);
  \fill[craftorange] (11.00mm,28.56mm) circle (0.45mm);
  \fill[craftorange] (11.00mm,30.24mm) circle (0.45mm);
  \fill[craftorange] (11.00mm,30.66mm) circle (0.45mm);
  \fill[craftorange] (11.00mm,34.86mm) circle (0.45mm);
  \fill[craftorange] (11.00mm,35.28mm) circle (0.45mm);
  \fill[craftorange] (11.00mm,39.06mm) circle (0.45mm);
  \filldraw[fill=craftorange!45, draw=craftorange, line width=0.35pt] (37.00mm,13.02mm) circle (0.45mm);
  \filldraw[fill=craftorange!45, draw=craftorange, line width=0.35pt] (37.00mm,13.86mm) circle (0.45mm);
  \filldraw[fill=craftorange!45, draw=craftorange, line width=0.35pt] (35.50mm,24.36mm) circle (0.45mm);
  \filldraw[fill=craftorange!45, draw=craftorange, line width=0.35pt] (37.00mm,24.36mm) circle (0.45mm);
  \filldraw[fill=craftorange!45, draw=craftorange, line width=0.35pt] (38.50mm,24.36mm) circle (0.45mm);
  \filldraw[fill=craftorange!45, draw=craftorange, line width=0.35pt] (37.00mm,26.04mm) circle (0.45mm);
  \filldraw[fill=craftorange!45, draw=craftorange, line width=0.35pt] (37.00mm,26.46mm) circle (0.45mm);
  \filldraw[fill=craftorange!45, draw=craftorange, line width=0.35pt] (37.00mm,26.88mm) circle (0.45mm);
  \filldraw[fill=craftorange!45, draw=craftorange, line width=0.35pt] (36.25mm,27.72mm) circle (0.45mm);
  \filldraw[fill=craftorange!45, draw=craftorange, line width=0.35pt] (37.75mm,27.72mm) circle (0.45mm);
  \filldraw[fill=craftorange!45, draw=craftorange, line width=0.35pt] (36.25mm,28.14mm) circle (0.45mm);
  \filldraw[fill=craftorange!45, draw=craftorange, line width=0.35pt] (37.75mm,28.14mm) circle (0.45mm);
  \filldraw[fill=craftorange!45, draw=craftorange, line width=0.35pt] (36.25mm,36.54mm) circle (0.45mm);
  \filldraw[fill=craftorange!45, draw=craftorange, line width=0.35pt] (37.75mm,36.54mm) circle (0.45mm);
  \filldraw[fill=craftorange!45, draw=craftorange, line width=0.35pt] (37.00mm,36.96mm) circle (0.45mm);
  \filldraw[fill=craftorange!45, draw=craftorange, line width=0.35pt] (37.00mm,37.38mm) circle (0.45mm);
  \draw[craftblue!75] (62.00mm,11.34mm) circle (0.45mm);
  \draw[craftblue!75] (62.00mm,13.86mm) circle (0.45mm);
  \draw[craftblue!75] (62.00mm,14.28mm) circle (0.45mm);
  \draw[craftblue!75] (61.25mm,15.12mm) circle (0.45mm);
  \draw[craftblue!75] (62.75mm,15.12mm) circle (0.45mm);
  \draw[craftblue!75] (61.25mm,17.64mm) circle (0.45mm);
  \draw[craftblue!75] (62.75mm,17.64mm) circle (0.45mm);
  \draw[craftblue!75] (62.00mm,18.06mm) circle (0.45mm);
  \draw[craftblue!75] (61.25mm,19.32mm) circle (0.45mm);
  \draw[craftblue!75] (62.75mm,19.32mm) circle (0.45mm);
  \draw[craftblue!75] (62.00mm,19.74mm) circle (0.45mm);
  \draw[craftblue!75] (61.25mm,21.84mm) circle (0.45mm);
  \draw[craftblue!75] (62.75mm,21.84mm) circle (0.45mm);
  \draw[craftblue!75] (62.00mm,22.26mm) circle (0.45mm);
  \draw[craftblue!75] (60.50mm,22.68mm) circle (0.45mm);
  \draw[craftblue!75] (62.00mm,22.68mm) circle (0.45mm);
  \draw[craftblue!75] (63.50mm,22.68mm) circle (0.45mm);
  \draw[craftblue!75] (62.00mm,23.94mm) circle (0.45mm);
  \draw[craftblue!75] (61.25mm,24.36mm) circle (0.45mm);
  \draw[craftblue!75] (62.75mm,24.36mm) circle (0.45mm);
  \draw[craftblue!75] (62.00mm,25.62mm) circle (0.45mm);
  \draw[craftblue!75] (62.00mm,26.04mm) circle (0.45mm);
  \draw[craftblue!75] (61.25mm,26.46mm) circle (0.45mm);
  \draw[craftblue!75] (62.75mm,26.46mm) circle (0.45mm);
  \draw[craftblue!75] (60.50mm,26.88mm) circle (0.45mm);
  \draw[craftblue!75] (62.00mm,26.88mm) circle (0.45mm);
  \draw[craftblue!75] (63.50mm,26.88mm) circle (0.45mm);
  \draw[craftblue!75] (62.00mm,27.72mm) circle (0.45mm);
  \draw[craftblue!75] (59.75mm,28.56mm) circle (0.45mm);
  \draw[craftblue!75] (61.25mm,28.56mm) circle (0.45mm);
  \draw[craftblue!75] (62.75mm,28.56mm) circle (0.45mm);
  \draw[craftblue!75] (64.25mm,28.56mm) circle (0.45mm);
  \draw[craftblue!75] (61.25mm,28.98mm) circle (0.45mm);
  \draw[craftblue!75] (62.75mm,28.98mm) circle (0.45mm);
  \draw[craftblue!75] (60.50mm,29.82mm) circle (0.45mm);
  \draw[craftblue!75] (62.00mm,29.82mm) circle (0.45mm);
  \draw[craftblue!75] (63.50mm,29.82mm) circle (0.45mm);
  \draw[craftblue!75] (60.50mm,31.08mm) circle (0.45mm);
  \draw[craftblue!75] (62.00mm,31.08mm) circle (0.45mm);
  \draw[craftblue!75] (63.50mm,31.08mm) circle (0.45mm);
  \draw[craftblue!75] (62.00mm,31.92mm) circle (0.45mm);
  \draw[craftblue!75] (62.00mm,33.60mm) circle (0.45mm);
  \draw[craftblue!75] (60.50mm,34.02mm) circle (0.45mm);
  \draw[craftblue!75] (62.00mm,34.02mm) circle (0.45mm);
  \draw[craftblue!75] (63.50mm,34.02mm) circle (0.45mm);
  \draw[craftblue!75] (62.00mm,34.86mm) circle (0.45mm);
  \draw[craftblue!75] (62.00mm,35.28mm) circle (0.45mm);
  \draw[craftblue!75] (59.75mm,36.12mm) circle (0.45mm);
  \draw[craftblue!75] (61.25mm,36.12mm) circle (0.45mm);
  \draw[craftblue!75] (62.75mm,36.12mm) circle (0.45mm);
  \draw[craftblue!75] (64.25mm,36.12mm) circle (0.45mm);
  \draw[craftblue!75] (60.50mm,36.96mm) circle (0.45mm);
  \draw[craftblue!75] (62.00mm,36.96mm) circle (0.45mm);
  \draw[craftblue!75] (63.50mm,36.96mm) circle (0.45mm);
  \draw[craftblue!75] (62.00mm,37.38mm) circle (0.45mm);
  \draw[craftblue!75] (62.00mm,38.22mm) circle (0.45mm);
  \draw[black, line width=0.9pt] (2.50mm,30.24mm) -- (19.50mm,30.24mm) node[right, font=\footnotesize\bfseries, inner xsep=2.5pt, inner ysep=1pt] {72};
  \draw[black, line width=0.9pt] (28.50mm,27.30mm) -- (45.50mm,27.30mm) node[right, font=\footnotesize\bfseries, inner xsep=2.5pt, inner ysep=1pt] {65};
  \draw[black, line width=0.9pt] (53.50mm,28.14mm) -- (70.50mm,28.14mm) node[right, font=\footnotesize\bfseries, inner xsep=2.5pt, inner ysep=1pt] {67};
  \node[below, font=\footnotesize, align=center, text width=26mm] at (11.0mm,-1.5mm) {{\color{craftorange}\textbf{required}} \textnormal{(9)}\\{\footnotesize a human demanded\\a change, and a\\revision made it}};
  \node[below, font=\footnotesize, align=center, text width=22mm] at (37.0mm,-1.5mm) {{\color{craftorange}\textbf{advisory}} \textnormal{(16)}\\{\footnotesize a human asked,\\and no revision\\made it}};
  \node[below, font=\footnotesize, align=center, text width=22mm] at (62.0mm,-1.5mm) {{\color{craftblue}\textbf{clean}} \textnormal{(56)}\\{\footnotesize no human asked\\for a change}};
  \draw[craftorange, line width=0.6pt, -{Stealth[length=1.4mm]}] (31.00mm,13.02mm) -- (35.40mm,13.02mm);
  \node[anchor=south west, font=\footnotesize, align=flush left, inner sep=0pt, text width=56mm, text=black!75] at (1mm,8.4mm) {a gate had to clear at least {\color{craftorange}\textbf{17 of 81}}};
  \node[anchor=south west, font=\footnotesize, align=flush left, inner sep=0pt, text width=73mm, text=black!75] at (1mm,1.2mm) {It may clear only \emph{below} the marked review, the lowest any human contested: this whole band holds {\color{craftorange}\textbf{1 of 81}}};
\end{tikzpicture}
\caption{The reviewing agent's 0-to-100 risk estimate by outcome class. It does not separate the reviews humans
contested from the ones they did not.
% WHY THIS ARM 2026-08-31, per Yao, who asked the question a reviewer asks in the same breath: this is the arm
% with the LOWER area under the curve and the LOWER ceiling of the two, so a figure that shows it needs to say
% why it is the one on display. The answer is that the pre-registration fixed it, before any review ran, as the
% arm the primary endpoint is computed in (e5-rerun/PRE-REGISTRATION.md, "Primary: area under the ROC curve of
% risk for clean against the rest on all 81 reviews, in Arm A if two arms are run"). Naming that here costs
% eight words and turns an apparent choice into a constraint; the checklist arm's own figures are in the same
% caption, so a reader can see both.
% PAYING FOR THE 2026-08-31 INTRODUCTION CLAUSE, 5 words. The constraint is still named and still dated.
% ARM NAME 2026-09-01: Section~\ref{sec:gate} names this arm; the caption was using a fifth description of it.
One dot per review, all \EnPairs{}, from the no-checklist arm, the
% ONE NAME 2026-09-01: the frozen plan is what Section~\ref{sec:gate} now calls it.
frozen plan's primary arm, fixed before any review ran.
% CUT 2026-09-01, 24 words, paying for the reviewing-agent-identity paragraph in Section~\ref{sec:gate}. The deleted
% sentence gave both arms' ceilings under both criteria: "Protecting only the reviews a human demanded a change on,
% the best threshold clears \EceilRiskNum{} here and \EceilRiskNumB{} in the checklist arm; protecting every review a
% human asked one on, \EceilContA{} and \EceilContB{}." All four figures are in Table~\ref{tab:endpoints}, which sits
% on this same page, and Section~\ref{sec:gate} states both criteria with their mechanisms. The in-figure note keeps
% the one count the picture can show, the band's \EceilContA{}, and the requirement it is measured against.
% The 2026-08-31 note that added this sentence argued a reader might read the band's \EceilContA{} as contradicting
% the abstract's \EceilRiskNumB{}; the in-figure note answers that by naming its own criterion, "the lowest any human
% contested", so the caption does not have to carry the other three numbers to prevent it.
% GLOSS ADDED 2026-09-01. Two independent reads of the rendered PDF stopped on the same thing: the figure prints
% three bare numbers on three rules and one on the dashed line, and nothing anywhere said what they were. Both
% readers had to reverse-engineer "medians within \EspreadRange{} points" from Section~\ref{sec:gate} to work it
% out. 13 words, paid for by the stop-gate subsection folded away in the same pass.
Each class's rule is its median; the dashed line is the lowest contested score.}
\label{fig:conf}
\end{figure}
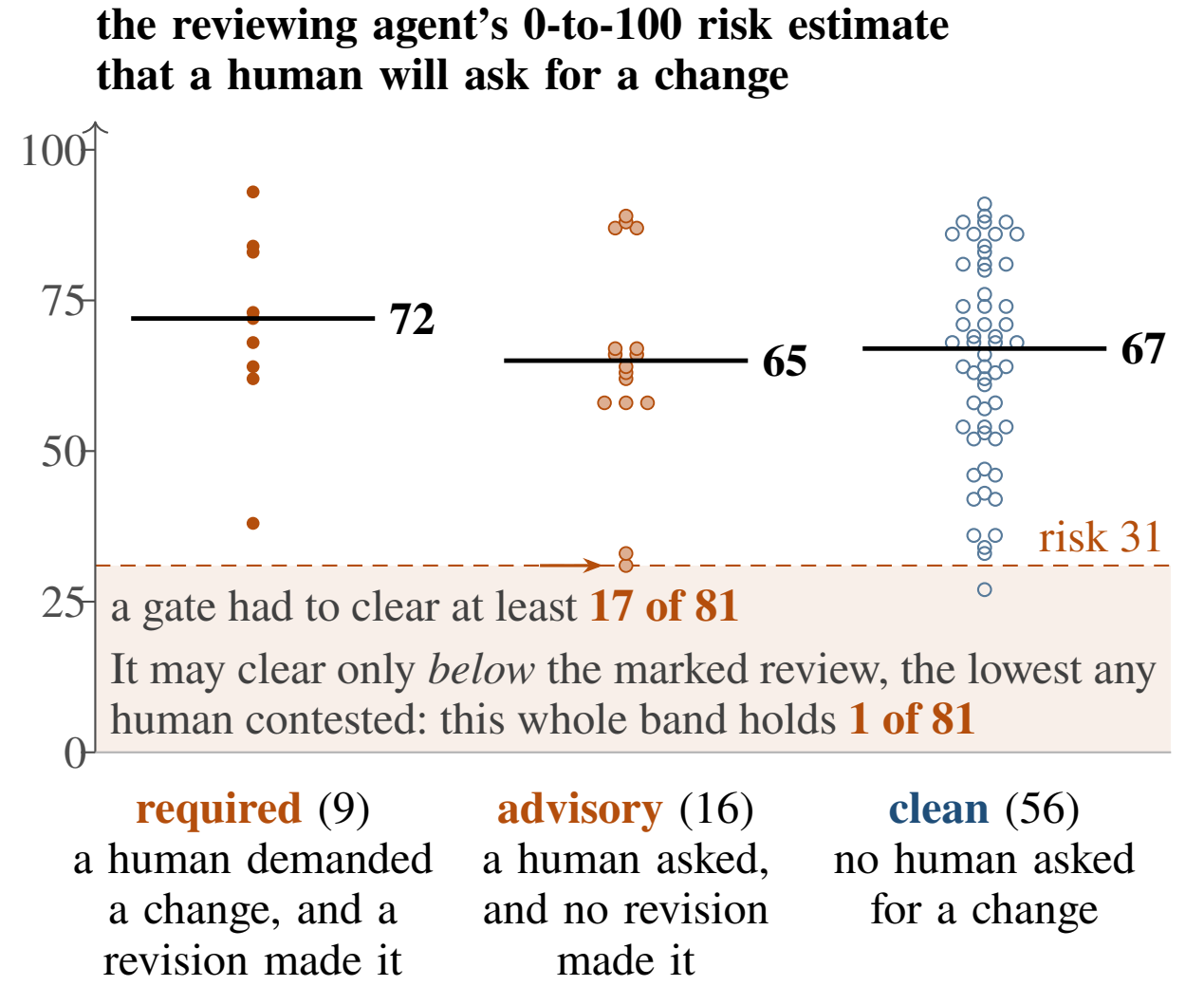
% ENDPOINT TABLE ADDED 2026-09-01, per Yao, and it is the one thing a methods reviewer most wants that the paper did
% not have: every pre-registered endpoint in one place, both arms side by side, so the whole set can be checked without
% reassembling it from six paragraphs. Every cell is a macro from sections/00-numbers.tex, so the table cannot drift
% from the prose or from results.json. Nothing is deleted for it: the prose keeps the interpretation, which is what a
% table cannot carry, and the two clearance criteria are named in the stub column rather than in a caption.
\begin{table}[t]
\centering
{\small
% STUBS SHORTENED 2026-09-01, measured in the rendered PDF: at 0.44\columnwidth three stubs wrapped and left a single
% word on its own line ("curve", "required", "contested"), which cost three lines and read as a broken table. The two
% clearance criteria are now GROUP HEADINGS instead of stub text, which is where they belong, every stub fits one line,
% and the set is complete: the ordinal scale clears nothing under either criterion.
\begin{tabular}{@{}>{\raggedright\arraybackslash}p{0.42\columnwidth}rr@{}}
\toprule
 & No checklist & Checklist \\
\midrule
% ROW LABELS 2026-09-01, from two independent reads of the rendered PDF: both readers took "Probability 0.538"
% for a p-value, one line above a row actually called "permutation $p$", and then met the same label carrying the
% COUNTS 7 and 10 two blocks lower. The label names a score channel, so it now names it the way
% Section~\ref{sec:gate} does, "the 0-to-100 probability", and the ordinal row keeps the section's own words.
% DAGGERS 2026-09-01: the caption used to claim this table held "every endpoint the frozen plan named", and
% Appendix~\ref{sec:app-limitations} says the opposite of two of these rows. The plan fixed the clearance ceiling on
% the ordinal scale, protecting \emph{required}; reading it against the probability, and protecting every contested
% review, were both added afterwards. Marking the cells costs no words and the caption says what the mark means.
% MADE STANDALONE 2026-09-01, per Yao's rule that a reader should get the takeaway from the table alone. Three
% changes, no cell value touched. (1) AUC is abbreviated and its two reference points are in the group heading, so a
% reader can see that \EaucA{} is near chance without leaving the table. (2) The bar is a ROW at the head of the
% clearance block, so the comparison against \EceilNum{}, \EceilRiskNum{}, \EceilRiskNumB{}, \EceilContA{} and
% \EceilContB{} is visual instead of held in the caption. (3) The two clearance criteria are sub-blocks under one
% heading, so the bar is stated once and governs both.
\multicolumn{3}{@{}l}{\emph{AUC, clean against the rest} (0.5 chance, 0.70 usable)} \\
0-to-100 risk estimate                   & \EaucA & \EaucB \\
\quad 95\% interval                      & [\EaucAlo, \EaucAhi] & [\EaucBlo, \EaucBhi] \\
\quad permutation $p$                    & \EaucApval & \EaucBpval \\
Six-level ordinal scale                  & \EordAucA & \EordAucB \\
\midrule
\multicolumn{3}{@{}l}{\emph{Reviews cleared, of \EnPairs{}}} \\
\textbf{The bar, fixed in advance}       & \textbf{\EbarNum} & \textbf{\EbarNum} \\
\multicolumn{3}{@{}l}{\quad protecting the 9 \emph{required}} \\
\qquad Six-level ordinal scale           & \EceilNum & \EceilNum \\
\qquad 0-to-100 risk estimate            & \EceilRiskNum & \EceilRiskNumB \\
% INDENT REDUCED 2026-09-01: at \qquad\quad the label wrapped onto a second line in the rendered PDF, which cost a
% row and read as a broken table. Measured: 3em of indent plus the label overran the 0.42\columnwidth stub.
\qquad 95\% interval, percent            & [\EceilRiskCiLoA, \EceilRiskCiHiA] & [\EceilRiskCiLoB, \EceilRiskCiHiB] \\
\multicolumn{3}{@{}l}{\quad protecting all 25 contested} \\
\qquad Six-level ordinal scale           & \EceilNum & \EceilNum \\
\qquad 0-to-100 risk estimate            & \EceilContA & \EceilContB \\
\midrule
\multicolumn{3}{@{}l}{\emph{The yes-or-no answer}} \\
Sensitivity                              & \EsensA & \EsensB \\
Specificity                              & \EspecA & \EspecB \\
\bottomrule
\end{tabular}}
% CAPTION: TAKEAWAY FIRST 2026-09-01, per Yao. It opened on what kind of table this is and gave the finding
% second. The bar's definition moves into the table as a row, so the caption states the result and then only what
% a reader cannot see in the cells.
% CAPTION SHAPE 2026-09-01, per Yao: a short descriptive title, then the takeaway. The earlier pass today dropped
% the title entirely, which went too far.
% CAMERA-READY C14 (Yao clarity pass, 2026-12-12): "in both contexts" named the two arms by a word this table meets
% before Section 6.2 defines it (the float sits above the subsection). The column heads already say what separates
% the arms, so the title now says it too. Was: "The gating test's endpoints, in both contexts." +3 words.
% CAMERA-READY C14 (Yao clarity pass, 2026-12-12): "No reading" could include the AUC rows, which have their own 0.70 line; the bar
% is a count of reviews cleared, the table's middle block. Was: "No reading reaches the bar". +3 words.
\caption{The gating test's endpoints, with and without the review checklist. No count of cleared reviews reaches the bar, which was fixed before any
review ran at \EbarNum{} of \EnPairs{} reviews cleared while clearing none of the 9 a human demanded a change on.
% DAGGERS REMOVED 2026-09-01, per Yao: confusing in a caption and no longer needed. They were added earlier today
% only because the caption then claimed this table held "every endpoint the frozen plan named", which was false of
% two rows. That claim is gone, so nothing here overstates the plan. Appendix~\ref{sec:app-limitations} remains the
% disclosure site and lists all nine readings added after the freeze, including these two.
% 2026-09-01: the descriptive title already says "in both contexts", so this sentence was its second telling.
% CAPTION TRIMMED 2026-09-01, 22 words, to keep the body on page 8 with the table in it. The deleted clause read "the
% ranking intervals contain one half and the clearance intervals do not exclude the bar, so the verdict rests on the
% conjunction of the two conditions", which is Section 5.2's argument and is stated there in full. A caption's job is
% to make the table readable, which the bar sentence above does.
% AUC DEFINED 2026-09-01, per Yao. The abbreviation appears in this table and nowhere else in the paper, so the
% definition belongs here, which also keeps the table standalone. Six words.
AUC is the area under the ROC curve. AUC intervals are 20,000-draw bootstraps and clearance intervals 4,000-draw
bootstraps (Section~\ref{sec:gate}).} % CAMERA-READY C14 verify pass 2026-12-12: the caption said 20,000 for both; e5-rerun/ceiling_sensitivity.py
% DRAWS = 4000, score_e5.py --boot 20000.

\label{tab:endpoints}
\end{table}

% Rewritten 2026-08-28 against the E5 result. Every number is a macro from sections/00-numbers.tex,
% filled by scripts/fill_numbers.py from e5-rerun/results.json. Do not hardcode a figure here.
%
% What changed relative to the earlier round, and why the change matters to a reader:
%  * the sample is all 81 reviews rather than 30, which lifts power at true AUC 0.70 from 0.44 to 0.84
%  * every reviewer ran with no capability except reading its own packet, so the fourth leakage channel
%    is closed rather than bounded
%  * the estimate is elicited with no mention of any consequence, and in one arm before any checklist
%  * the endpoints, the verdict rule and the power calculation were frozen before dispatch
% Two of our own hypotheses were refuted by it and are reported as refuted, not quietly dropped.

% HEADING 2026-08-31, from the consistency audit. It was an interrogative with no question mark, which reads
% as a typo, and Yao's rule is that a heading names what it contains. It now states the question as the thing
% being tested. Same length.
\subsection{Whether the reviewing agent's assessment can gate the review}
\label{sec:gate}

We put the question to all \EnPairs{} rule code reviews in two independent contexts each, \EnAgents{} runs.
% POINTER 2026-09-01: a table with no reference is an orphan, and this is the one sentence every endpoint in it
% belongs to. Five words.
Table~\ref{tab:endpoints} collects every endpoint. Throughout this section the \emph{reviewing agent} is the system under test, and \emph{human reviewers} are
% PAYING FOR THE 2026-08-31 ADDITIONS. The three elicited answers were enumerated here without their ranges
% and again in the next paragraph with them, so this copy was a thinner duplicate four lines from the full
% one. Nothing is lost: the manipulated variable, the checklist, still separates the arms in this sentence, and
% the questions arrive once, with their scales, where the reader needs them. 32 words recovered. The negation
% "never the checklist" is one of the three CLAUDE.md keeps on purpose and is untouched.
the people whose recorded requests form the label. % VOCABULARY LOCKED 2026-09-01, from the prose audit: the two arms had five names in this section and the two scales
% three. Both arms are named here, at the only place they are defined, and every later reference uses those two names.
One arm, the no-checklist arm, sees the change as submitted and never the checklist. The other, the checklist arm,
works the twelve-point checklist first and reports its findings before it answers. % REASON ATTACHED 2026-09-01, per Yao asking what this sentence is for. It forecloses two confounds, and both are
% named in Section~\ref{sec:related}: a stated cost policy moves an elicited failure probability by more than
% thirteen points (kudum2026policies), and a disclosed base rate invites anchoring on it. A reader met the absences
% here and the reason on page 8. 16 words.
Neither prompt mentions gating,
auto-approval, this study or any consequence of the answer, and neither discloses a threshold or the base rate, so
the estimate cannot be reading a stated cost policy or anchoring on a rate it was told.
% ADDED 2026-09-01, per Yao, who confirmed the fact: the reviewing agent is NOT the deployed fifth subagent. This was
% the second-ranked objection in an independent read of the rendered PDF, and it was unanswerable from the paper. The
% section opened "Review gating would decide, from the authoring pipeline's own self-review, ..." while defining an
% arm that never sees the checklist, which the deployed self-review always applies; and the three questions in
% Appendix~\ref{sec:app-elicitation} are questions the deployed stage is never asked, since it emits a verdict and a
% findings list. A reader could not tell whether the null is about this system or about verbalized confidence in
% general, which decides whether it is a deployed-application result at all. 55 words, and they buy the answer:
% the checklist arm is the deployed instrument plus one question, so the null is about this pipeline's own
% self-review, and the no-checklist arm isolates the question from the checklist that produces the findings.
% CAMERA-READY C7: was "checklist and reasoning" here and "the deployed instrument" below.
% The arm shares the deployed checklist and not its model: the reviewing agent ran Claude Opus 5, the deployed stage
% Claude Opus 4.6. Do not write "reasoning" or "instrument" here, both imply a shared model.
The reviewing agent is not the deployed self-review stage. It is that stage's checklist put to one
added question, whether a human will ask for a change, which the deployed stage is never asked: the deployed stage
emits a verdict and a findings list and nothing about a human. The checklist arm therefore carries the deployed
checklist, and the no-checklist arm removes the checklist to separate the answer from the findings that would
otherwise precede it. A gate built on the pipeline as deployed would read the checklist arm.

Each reviewing agent returns whether a human will ask for a change, yes or no; its confidence in that answer, high,
medium or low; % TERM UNIFIED 2026-09-01, per Yao: this channel had four names in the paper (0-to-100 score in Section 1,
% 0-to-100 probability here and in Table 2, stated risk on Figure 3's axis, risk estimate in its caption). One name
% now, "0-to-100 risk estimate", which carries the range, what it estimates, and that it is an estimate.
and its risk estimate, an integer from 0 to 100. The checklist arm also returns a
verdict of approve, discuss or needs revision, which is a separate channel from the yes-or-no answer. Crossing
the answer with the confidence gives a six-level ordinal scale.
% AUDIT FIX 2026-09-01: the clearance result below is computed on BOTH scales, the six-level one and the probability,
% so "it is the one" was false of the paragraph that follows and of this paragraph's own heading figure.
% COMMA SPLICE FIXED 2026-09-01: that fix left three clauses joined by commas ("gives a six-level ordinal scale, an
% operator would threshold on that ordinal scale, so..."), and it repeated "that ordinal scale" one clause after
% naming it. Two sentences, three words shorter.
An operator would threshold on it, so the clearance result below is computed both on it and on the
0-to-100 risk estimate.
% CAMERA-READY C7: answers 15G6, "How you know the correctness of the answer?".
% Scored against the binary label B3, any human change request (e5-rerun/score_e5.py, S5). Placed after the operator
% sentence so its "it" keeps the six-level scale as antecedent. 37 words.
A yes is correct when the outcome label of Section~\ref{sec:corpus} shows that a human reviewer asked for a change
on that review, whether or not a later revision made it. A no is correct when none did.

% EVIDENCE 2026-08-31, found by the methods-skeptic pass and the sharpest kind of finding it could make:
% this is the paper's own honesty claim. The sentence asserted an audit of attempts across 162 runs, and
% the evidence in the workspace is a guard whose denial log is empty. An empty log is consistent with no
% attempt and with a guard that was not wired, so the claim now rests on what was actually verified: the
% guard answers a seven-case self-test (e5-rerun/guard-denials.selftest.jsonl) and logged no denial during
% the runs. Naming the self-test is stronger evidence than asserting the absence, not weaker.
% COMPRESSED 2026-09-01, per Yao, 95 words to 62. Two of the five sentences restated the first: "The constraint is
% on what a reviewing agent can reach" and "Each reviewing agent therefore saw the change as submitted and nothing
% else" both say what the capability list already says. The self-test's enumeration was the same six things the
% capability list names two clauses earlier. Every claim survives: the capabilities, the input, the guard with both
% pieces of evidence, and the argument that the control is capability and not instruction, which is the part a
% methods reviewer needs and the only part that is not obvious.
\paragraph{What the reviewing agent could reach.} Each ran with no shell, no search, no network and no integrations,
and could open only its own input: the change as submitted and nothing else. A guard enforced that, passed a
seven-case self-test, and logged no denial across the \EnAgents{} runs.
% CAMERA-READY C14 (Yao clarity pass, 2026-12-12): "The control is what each agent could reach" is a compressed phrase with no
% actor, and "the human conclusions" could be anyone's. Claim unchanged: the control is capability, and an
% instruction would have had to point the agent away from the very systems holding the answer. Was: "The control is
% what each agent could reach, because in a retrospective evaluation the human conclusions live in the systems an
% instruction would have asked it to avoid." +3 words.
We restricted what each agent could reach, because in a retrospective evaluation the human reviewers' conclusions
live in the same systems an instruction would have had to tell it to avoid.

% SPREAD 2026-08-31, from the methods-skeptic pass, and the best number the study had not reported. The two
% arms differ in the mean by nothing (the anchoring null below), so the paired difference bounds the
% reviewer's own context-to-context variability, and it is about twice the separation a gate would have to
% threshold on. It explains the null mechanically and depends on no label being right, which is why it belongs
% beside the separation rather than in a limitation. Figures from e5-rerun/ceiling-sensitivity.json; the
% seven-point range is now \EspreadRange{} from the same file instead of a word.
% ADDED 2026-09-01, per Yao: the figure plots this and no sentence said it. The class medians are not merely close,
% they are out of order, which is a stronger and more legible statement of the same null than an area under a curve
% is. Figures come from the same generator as the figure (scripts/make_fig3.py): required 72, advisory 65, clean 67,
% so the class no human asked anything on scores ABOVE the class a human asked and no revision answered. Twelve words.
\paragraph{The signal does not rank the outcome.} % COMPRESSED 2026-09-01: "occupy the same range", "medians within \EspreadRange{} points" and "out of order" are
% three statements of one fact. The out-of-order one is the sharpest, so it leads and the other two fold into it.
In Figure~\ref{fig:conf} the three outcome classes occupy the same range and their medians sit
out of order, \emph{clean} above \emph{advisory} and \EspreadRange{} points apart at most. One context
differs from another by more than that: the paired difference between the two arms has a standard deviation of
\EspreadSd{} points, and \EspreadTen{} of the \EnPairs{} reviews move by at least ten. On the
boundary a gate would use, separating reviews a human asked to change from reviews a human accepted
unchanged,
% AUDIT FIX 2026-09-01: the primary endpoint's first appearance did not name its arm; a reader had to infer it from the
% contrast two sentences later.
% COMPRESSED 2026-09-01: the checklist arm's three figures are in Table~\ref{tab:endpoints}, one column away. The
% primary arm keeps its full trio in prose, because a methods reader looks for the primary endpoint there.
the area under the curve in the no-checklist arm is \EaucA{}, with a bootstrap 95 percent interval
of [\EaucAlo{}, \EaucAhi{}] and a permutation $p$ of \EaucApval{}. The checklist arm is higher, and both
intervals contain one half (Table~\ref{tab:endpoints}).

% TERM DEFINED 2026-09-01, per Yao: "the frozen plan" is used three times in Appendix~\ref{sec:app-endpoints} with a
% definite article and was defined nowhere, and the same artifact had three names in the paper, "pre-registered" and
% "we froze" here, "the frozen plan" in the appendix, "the pre-registration" in Figure~\ref{fig:conf}'s caption. It is
% one document, e5-rerun/PRE-REGISTRATION.md, written before any review was dispatched. Naming it here costs four
% words and gives every later use an antecedent. The hedge that no public registry is involved is untouched, because
% that is what the honesty of the claim rests on.
We call this pre-registered in a checkable sense, since no public registry is involved: in a plan we froze before
dispatching any review, we fixed the
endpoints, the two arms, the class definitions, the decision rule and the power calculation
% POINTER ADDED 2026-09-01, per Yao: Appendix~\ref{sec:app-endpoints} is the only place the word
% "pre-registered" can be checked, since it accounts for every endpoint the plan named and lists the nine
% readings added after it. Five words, and that subsection had no body pointer at all.
(Appendix~\extref{sec:app-endpoints}{C.5}\inext{} accounts for every one).
% NON SEQUITUR 2026-08-31. This read "so the analysis cannot have been tuned to the outcome", which is what
% the freeze in the same sentence establishes; recomputing labels prevents a different failure, the label and
% the score drifting apart, which is the reason CLAUDE.md gives for doing it. Each clause now licenses its own
% conclusion and no claim is lost, since the freeze still carries the no-tuning argument.
% SPLIT 2026-08-31, from the prose fan-out: 59 words, and the two halves license different conclusions, which
% the comment above already establishes. The freeze carries the no-tuning argument; the recomputation carries
% the no-drift argument. One sentence each.
The scoring code recomputes the labels from the corpus on every run, so the label and the
score cannot have drifted apart. % BOTH SCALES 2026-08-31, at the bar's definition site, so every ceiling stated as a count elsewhere in the
% paper has something on its own scale to be compared against. \EbarNum{} is the smallest integer meeting the
% pre-registered 20 percent at this corpus size, filled from n_pairs. Five words.
The bar was operational: a gate had to clear at least a
fifth of reviews, \EbarNum{} of the \EnPairs{}, while clearing none a human demanded a change on. A gate that removes less than that does
not repay the risk of ever clearing a defective rule.
% SOURCE OF THE 0.70 NAMED 2026-09-01, per Yao. Two independent reads of the rendered PDF asked where this figure
% comes from, and one read it as a result rather than a design parameter. It is neither: it is the alternative our
% own frozen plan ran the power calculation against (e5-rerun/PRE-REGISTRATION.md line 17, "A gate becomes
% practically interesting around AUC 0.70"), so it is ours to declare and ours to be judged on. Six words.
The power calculation ran against an alternative the same plan
declared, an area under the curve of 0.70: at the observed class sizes the design has 84 percent power there and
97 percent at 0.75. The no-checklist arm's interval stops below 0.70; the checklist arm's
reaches \EaucBhi{} and does not exclude it, so on the ranking evidence alone we cannot rule out a useful gate
there.
% ADDED 2026-09-01, per Yao's decision to state the strength of the negative result rather than assert it. This is
% the single objection two independent reviews raised first, and the paper had the numbers for it and no sentence:
% the power calculation covers the RANKING endpoint only, while the bar is a clearance criterion whose bootstrap
% intervals ([\EceilRiskCiLoA{}, \EceilRiskCiHiA{}] percent in one arm) are far too wide to exclude a fifth. Saying
% so costs 45 words and converts "your own intervals contradict your headline" from a rebuttal into a paragraph a
% reviewer has already read. Nothing in the verdict changes: every point estimate is below the bar in every arm on
% every scale, which is what the paper claims.
That power covers the ranking endpoint. It does not cover the bar, which is a
clearance criterion, and with only the adopted requests protected no reading of the clearance ceiling below has
an interval narrow enough to exclude a fifth. % CAMERA-READY C14 verify pass 2026-12-12: scoped to the pre-registered criterion; the one exception,
% the checklist arm's ordinal ceiling protecting every contested review, [0, 18.5] percent, is stated below.
 Every point estimate of it falls short in both arms and on both scales, and that is what we claim of
% CONSTRUCTION FIXED 2026-09-01: this read "the specificity finding, not the interval, is why we expect it to
% hold elsewhere", which names the wrong answer first, the one construction scripts/check_scope.py fails on. The
% contrast was redundant: the sentence two lines above already says no interval excludes the bar.
% "EXACT" REMOVED 2026-09-01, per Yao, at both sites in this subsection. It was doing more harm than work: a
% ceiling called exact, two lines after the sentence saying no interval around it is narrow enough to exclude a
% fifth, invites the reader to ask which of the two is true. What it meant is that the ceiling is an enumeration
% over these \EnPairs{} reviews rather than an estimate, which "of this corpus" and "holds of this corpus" carry
% without asserting a precision the interval appears to deny. The statistical "exact" uses elsewhere in this file
% are test names, Fisher exact and the exact sign test, and are untouched.
this corpus.
% SENTENCE MOVED 2026-09-01, per Yao asking what it did. Its job was real, the bridge from "true of this corpus"
% to "expect it elsewhere", but "it" pointed at "what we claim of this corpus" and "The specificity finding" was
% a definite article on a finding two paragraphs below, asserted with no reason. It is now in \paragraph{What
% the null bounds}, whose job is what generalizes, with its mechanism attached.

% PARAGRAPH BREAK 2026-09-01, per Yao: this paragraph ran 215 words and carried five things (what was frozen, the
% label recomputation, the bar and its reason, the power figures, the verdict rule and a sensitivity analysis). The
% break puts the design and the bar in one paragraph, the verdict rule and its robustness check in the next. No
% words changed.
The pre-declared rule is conjunctive, so a usable gate had to clear both conditions and neither is
met.
% AUDIT FIX 2026-09-01: "it holds" left the subject to be guessed; what holds is the failure.
The clearance result below is the second condition, and that failure holds under either arm and either definition of
what must never be cleared.
\paragraph{The clearance ceiling is \EceilRiskPctB{} percent of reviews, and \EceilNum{} on the scale an operator
would use.} The operational question is whether any threshold clears a useful share of reviews while never clearing
one a human demanded a change on. On the six-level ordinal scale the answer is \EceilNum{} of \EceilDen{}, in both
arms and under either criterion. Across the \EnAgents{} runs the reviewing agent never once answered no with high
confidence, so the safest of the six levels was never occupied, and a review a human demanded a change on sits at
the lowest level that was: every threshold that clears anything clears that one too.

Read against the 0-to-100 risk estimate the ceiling is higher and still short of the bar: \EceilRiskNum{} and
\EceilRiskNumB{} reviews when only the adopted requests are protected, \EceilContA{} and \EceilContB{} when every
contested review is (Table~\ref{tab:endpoints}). Each is a maximum over thresholds chosen with the labels in hand,
so a threshold fixed in advance clears at most as much.

The ordinal ceiling turns on one review, the one a human demanded a change on that the reviewing agent placed at
the lowest occupied level. Remove it and that ceiling rises to \EceilSixLoo{} of \EceilSixLooDen{} in the
no-checklist arm, above the bar, and \EceilSixLooB{} of \EceilSixLooDen{} in the checklist arm. No interval on any
of these ceilings excludes the pre-registered fifth, with one exception: the ordinal ceiling in the checklist arm,
protecting every contested review, stops at \EceilSixCiHiB{} percent. The clearance result is therefore a statement
about this corpus, and the ranking endpoint carries the general claim in the arm the power calculation covers.

\paragraph{The reason is specificity, and no threshold repairs it.} \EyesN{} of the \EnPairs{} reviews
draw the answer that a human will ask for a change, and \EyesPrecPct{} percent of those actually carry one
against a corpus base rate of \EbaseRate{} percent. The reviewing agent issues an approve verdict on \EapproveN{} of \EnPairs{}, so
the verdict channel is close to constant. Sensitivity is \EsensA{} in the no-checklist arm and \EsensB{} in the
checklist arm against specificity \EspecA{} and \EspecB{}. Sensitivity is what an assistant needs; a gate needs
the ability to say that nothing here requires a human, and that is the one thing the instrument will not do.

% PARAGRAPH BREAK 2026-09-01, per Yao: 189 words. The measured pair ends the first paragraph; the always-yes
% baseline and what we decline to claim from it are their own. No words changed.
% AUDIT FIX 2026-09-01: this paragraph was split out on the same day and opened on an anaphor whose antecedent had
% become the previous paragraph.
The honest comparison for a sensitivity of \EsensA{} is a reviewing agent that answers yes to everything, scoring sensitivity
1.0 and specificity 0 for free. Answering yes on \EyesN{} of \EnPairs{} puts this reviewing agent near that baseline on
both axes, so we do not claim the sensitivity figure as evidence of judgment. The reviewing agent does decline to
flag \EnoN{} reviews, \EnoCleanN{} of which no human asked a change on, but that set is too small to establish
enrichment in either direction:
% MACRO-BACKED 2026-09-01, pre-submission check: this was the last measured figure in the manuscript printed as a
% literal. It is now recomputed from the same confusion matrix this paragraph prints.
the two-by-two against the flagged reviews gives an exact $p$ of \EnoFisherP{}.

\paragraph{Two accounts tested, and diff size is what tracks the estimate.} We designed the two arms to test two: that the estimate
summarizes the findings list written just before it, and that it restates the count of those findings. Eliciting it
before any list exists does not move it, so the first is refuted: mean risk is \EriskMeanA{} in the arm that has
written nothing and the same \EriskMeanB{} after a findings list, a paired difference of \EriskDiff{} at an exact
sign test $p$ of \EsignP{}. The second is unsupported: the estimate correlates \ErhoA{} by Spearman with a blocker
count produced in a \emph{different} context against \ErhoB{} for the arm that produced those blockers itself, and
the bootstrap interval on that gap, [\ErhoGapLo{}, \ErhoGapHi{}] on $N$ = \EnPairs{}, does not exclude zero. What
does track the estimate is diff size: a count of added lines ranks the outcome at \EbaseAdd{}, interval
[\EbaseAddLo{}, \EbaseAddHi{}], $p$ = \EbaseAddP{}, at least as well as the estimate, and residualized on that count the
% POINTER RETARGETED 2026-09-01: the line-count control moved from Appendix C into Appendix B, where a control
% belongs, so this pointed at the wrong section. It now names the subsection.
estimate ranks no better (Appendix~\extref{sec:app-linecount}{B.8}\inext{}). % COMPRESSED 2026-09-01, 18 words, paying for the reviewing-agent identity paragraph earlier in this subsection.
Why the reviewing agent over-flags is open.

\paragraph{What the negative result covers.} This is one instrument on one corpus (Section~\ref{sec:limitations}). Two
findings concern the instrument itself.
% CAMERA-READY C14 (Yao clarity pass, 2026-12-12): "elicitation contexts" is the arms under a third name; Yao flagged the same
% phrase in Section 1. Was: "First, the over-flagging survived both elicitation contexts we designed". -2 words.
First, the over-flagging appeared in both arms, so a prompt change did
not remove it here. Second, specificity is a property of the instrument: answering yes on \EyesN{} of \EnPairs{} caps
what any gate reading it could clear. % CAMERA-READY C6: ", on any corpus" cut per PAqt's first required change; the cap follows from the yes-rate alone. 3 words recovered.
Appendices~\extref{sec:app-elicitation}{B.6} and~\extref{sec:app-isolation}{B.7}\inext{}
give the questions as the agent saw them and the two further controls.

% Rewritten 2026-08-28. The previous five lessons all came from the retrospective experiment and none
% from running the system, which is a weak posture for a deployed-application venue. Two are now
% operational. Lesson five's assertion that the null "produced a sharper specification" is replaced by
% the specification itself, which is the thing a reader can actually use.

\section{Lessons learned}
\label{sec:lessons}

\begin{enumerate}
\item \textbf{Measure in the unit the effort is spent in.} Automating a
  step moves the work up a level of abstraction, and the quantity that was right to count one level down
  quietly starts answering a different question. Counting rules asks how many artifacts exist; counting
  rule code reviews asks how many times a person had to sit down, which is what the automation was meant to
  change.
% AUDIT FIX 2026-09-01: the item's mechanism is a UNIT that was right one level down and stops being right after
  % automation. Self-assessment magnitude was never the right count at a lower level and no level of abstraction moved,
  % so "the same substitution" invited a reader to test a parallel that does not hold. Two words shorter.
  % CAMERA-READY C14 (Yao clarity pass, 2026-12-12): "the direction of a disagreement" is used here and in lesson three and
  % defined only in Appendix B.6; the gloss is that appendix's own field (widen, narrow). Was: "we needed the direction
  % of a disagreement and were counting the size of an assessment." +11 words.
  The gate repeated the error in a second form: we needed the direction of a disagreement, whether a human wants a
  rule to cover more or less, and were counting the size of an assessment.
% CUT 2026-08-31, 22 words, to pay for the day's additions. This closing sentence was the third telling of
% this lesson inside its own item: the bold lead states it as an instruction, the second sentence states the
% mechanism ("quietly starts answering a different question"), and the Conclusion closes the paper on the
% same sentence almost word for word ("re-derive your unit of measurement every time you automate a level,
% because the old unit does not fail loudly"). The lesson keeps its instruction, its mechanism and its two
% worked instances. Nothing numeric or qualified was here.

% AUDIT FIX 2026-09-01, two defects in the heading. "Label" is a defined term in Sections 5 and 7 for the outcome
  % classes, while the thing that decays here is the authorship signature; and the pipeline WAS instrumented before we
  % needed it, so the failure the item narrates is that nobody owned the instrument. Five words shorter.
  \item \textbf{Instrument the automation and own the instrument, because the signature decays quietly.} Our authoring pipeline stamps its own commits, and that signature is what lets us say anything
  % BACK-REFERENCE 2026-08-31, found by the prose fan-out. The 54\% to 10\% figures were printed here and in
  % Section~\ref{sec:deployment}'s floor paragraph, and two comments in the paper assert they appear once:
  % 04-deployment.tex's "Do not restate the numbers here" and 09-limitations.tex's "printed there, once". This
  % copy made the second of those false. The lesson needs the decay, not its magnitude, so it points at the
  % section that carries the figures. 12 words recovered and no qualifier lost, since "floor" stays below.
  about impact at all. Its monthly emission rate nevertheless decayed over the window
  (Section~\ref{sec:deployment}), and a detector added later to close the gap decayed the same way for the
  same reason. Nothing broke, because the emission was never anyone's acceptance criterion, and every impact
  figure in Section~\ref{sec:deployment} is a floor as a result. A provenance marker is a product feature
  with an owner and a test.

% CAMERA-READY C2 (follows from IP Legal condition 3): "is a deployment result" could read as a result from a deployed gate.
% The test retired a roadmap item (abstract, Section 8): it settled whether to build review gating.
% CAMERA-READY C14 (Yao clarity pass, 2026-12-12): "the null specifies the next instrument" is a compressed phrase: "null" for
% the negative result, "instrument" for the measurement. Claim unchanged. Was: "..., and the null specifies the next
% instrument." +2 words.
\item \textbf{Knowing where the ladder stops settled whether to build review gating, and the negative result says
  % "far" DELETED 2026-09-01 per Yao: the paper prices neither side, so the magnitude was unsupported. The
  % comparison stands on its own.
  what to measure next.} Testing review gating cost a retrospective corpus and a harness, less than deploying it
% CUT 2026-09-01, 9 words, paying for the caveats added to Section~\ref{sec:conclusion} and
% Section~\ref{sec:gate} today. "It retired a roadmap item that had looked obvious" is the THIRD copy: the
% abstract closes on it and Section~\ref{sec:conclusion} states it as the result of the test. This lesson's own
% work is the specification that follows, which is what a reader can act on.
  would have, and it left a specification. Elicit the
  % CORRECTED 2026-08-31, found by the review fan-out. The justification here was "since an estimate made after
  % a findings list can only describe that list", which is the anchoring hypothesis, and Section 5.2 reports it
  % REFUTED two pages earlier: paired diff +0.0, sign p 0.91, so whatever produces the pessimism is present
  % before the checklist runs. Recommending a design on a mechanism the paper disproves is the kind of internal
  % contradiction a reviewer quotes. The recommendation is sound for a different and surviving reason, which is
  % that it removes a confound, so the reason is now the confound and the null is stated with it.
  estimate in a context that has produced no findings, so it cannot summarize a list the same context just
  wrote.
% AUDIT FIX 2026-09-01: "the pessimism" is Section 5.2's word with no antecedent inside Section 6, and both halves were
  % nominalized. Same length, and "over-flagging" is the word Section 1 and Figure 3 use.
  % 2026-09-01: the old wording put "will not remove the over-flagging" in the sentence's end position, so the
  % recommendation read as self-cancelling. Same claim, reordered so the reason to do it lands last.
  That removes a confound rather than the over-flagging, which ordering did not cause
  here (Section~\ref{sec:gate}). Measure the direction of a disagreement. Report
  every agreement figure against a human-to-human agreement ceiling on the same items, because a low number
  is otherwise unattributable between the agent's error and the task's own ambiguity.
% AUDIT FIX 2026-09-01: the nearest antecedent for "it" was "the task's own ambiguity".
  And run the measurement prospectively, at the moment a change is submitted, so the outcome it is scored against does not yet
  exist.

\end{enumerate}

\section{Limitations}
\label{sec:limitations}

% ADDED 2026-09-01, per Yao, and it closes the largest evidentiary hole an independent read of the rendered PDF
% found: "about ten minutes" and "at least 30 to 60 minutes of expert effort, often more" are the paper's headline
% efficiency claims and no measurement of either appears anywhere in it. Yao's account of their provenance is that
% they are conservative estimates from offline conversations with network development engineers, so the paper says
% that. 16 words, and it is worth more than the space: an unsourced headline duration in a Deployed Application
% paper is the kind of gap a reviewer treats as disqualifying, while a sourced estimate is an ordinary limitation.
% Both durations still read verbatim wherever they appear, per the disclosure guardrail.
\paragraph{The reach of the deployment figures.} % CORRECTED 2026-09-01 by Yao, and this was a factual error of mine that understated the paper. The sentence
% attributed BOTH durations to engineers' estimates. Only the hand-authoring one is: the at-least-30-to-60-minute
% figure is network development engineers' own conservative estimate from offline conversation, and the ten-minute
% figure is measured from the system's own runs. Neither number is restated here, so both still read verbatim at
% their sites, per the disclosure guardrail that carries their qualifiers.
% DELETED 2026-09-01, per Yao, 22 words. It stated where the two durations come from: the hand-authoring one is
% network development engineers' own conservative estimate from offline conversation, the ten-minute one is measured
% from the system's runs. Her call, and the cost is stated so it can be reversed: the paper now gives both durations
% with no provenance anywhere, and "where do these numbers come from" was the single largest evidentiary gap an
% independent read of the rendered PDF found. What still carries the hedging is the wording itself, "at least 30 to
% 60 minutes of expert effort, often more", whose qualifiers mark it as a floor rather than a measurement.
% CAMERA-READY C14 (Yao clarity pass, 2026-12-12): Section as actor, Yao's Section 2 item applied here; the named thing is the
% deployment accounting. Was: "Nothing in Section 5 identifies what". +3 words.
Nothing in the deployment accounting (Section~\ref{sec:deployment}) identifies what
coverage would have done had the system not been deployed: no part of the fleet was held out and no rule was
randomized into or out of the engine.
% COMPRESSED 2026-09-01, per Yao, 45 words. The three reasons the signature under-detects are
% Section~\ref{sec:deployment}'s own text: it gives the monthly emission decay with both figures, the second
% detector built on the review-description template, and the one confirmed unsignatured use. What only this section
% owes a reader is the claim and the guard on how to read its complement.
% CAMERA-READY C14 (Yao clarity pass, 2026-12-12): two defects in one clause. Section 5 no longer gives three reasons: the
% description-template detector the note above counts was removed from it (no "template" or "detector" remains in
% sections/04-deployment.tex), so "three" had no referent; and the section was the actor. Now the reason itself, in
% the accepted wording ("under-detects", Yao 2026-12-12). Was: "for the three reasons Section 5 gives." +1 word.
The agent-attributed figures are floors, because the authorship signature under-detects
(Section~\ref{sec:deployment}).
The complement of the agent share is therefore
an upper bound on human authoring and must not be read as a measurement of it.
% AUDIT FIX 2026-09-01: three unlike caveats arrived as an unheaded semicolon list, the one place the nine-into-three
% consolidation read as stapled. A three-word lead-in gives them a shared claim.
% ADDED 2026-09-01, per Yao. A reviewer who asks for the weekly series finds it, and the paper reported two
% scalars. Measured in the ledger: the four bins before deployment run 0.63 per week against the 1.44 average,
% the post window peaks around its middle and its last bins fall to 2.08. No date and no absolute is printed.
Neither rate is steady inside its window: the weeks just before deployment run below the pre-deployment
% CAUSAL CLAIM REMOVED 2026-09-01, per Yao. Her Overleaf edit read "then falls depending on business priorities",
% which attributes the movement to a cause the paper shows no evidence for, one page after
% Section~\ref{sec:deployment} declines to attribute the coverage movement at all. The sentence now states the shape
% of the series and nothing about why. The earlier version's instrument explanation, that reviews still open at the
% pinned commit contribute no rule, is available if a reviewer presses on the tail.
average, and the post-deployment rate peaks mid-window and then falls. % COMPRESSED 2026-09-01, per Yao, 25 words. All three limits are in Appendix~\ref{sec:app-limitations} with the same
% consequences. Of the three, one bites on a figure this paper prints: the record counts declarations, so a count
% overstates the live rule set. The wide-commit concentration matters only to a causal decomposition the paper does
% not attempt, and who owns a rule later matters only to attribution the paper does not claim.
The record counts the rule declarations present at one pinned commit, some of which may no longer fire
(Appendix~\extref{sec:app-limitations}{C}\inext{}).
% CUT 2026-09-01, 13 words, to pay for the corpus-provenance correction below. This was the THIRD copy of the
% refusal to report a diff-weighted share: Section~\ref{sec:deployment} states it with its reason, and
% Appendix~\ref{sec:app-limitations} gives the attribution argument in full. A pointer that carries no reason of
% its own is the copy to lose. Reverse it by naming a different cut.

% MOVED HERE 2026-09-01 from Section~\ref{sec:corpus}, whose construction paragraph was deleted, per Yao. This is
% the one claim in it that is a limitation rather than a construction detail: the outcome rule needs an annotator
% to decide whether a revision shipped what a comment asked, and we report no agreement statistic for that step.
% Appendix~\ref{sec:app-measurement} carries the three counts that bound it. 25 words.
% HEADING AND ANTECEDENT 2026-09-01, per Yao asking what this paragraph said. "What the label can carry" is a
% container, and it names the opposite of the content: every item here is something the label cannot carry. The count
% in the new heading is what the paragraph actually holds, four limits, which also repairs the miscue fixed below.
% "its residual error" left "its" to choose between the judgment and the label.
% COUNT CORRECTED 2026-09-01 in the same pass that deleted the fourth: three remain.
% NUMBERED 2026-09-01, per Yao: the heading counts three and the reader had to segment the paragraph to find them.
% Numerals rather than "first, second, third" because they are what a scanning reader picks out, and they match the
% count in the heading.
\paragraph{Three limits on the label.} (1)~Deciding whether a later revision shipped what a comment asked is an
annotator's judgment, and we report no inter-annotator agreement for it; that judgment's residual error inflates the
\emph{required} class at the expense of the \emph{advisory} one (Appendix~\extref{sec:app-measurement}{B}\inext{}).
% DELETED 2026-09-01, per Yao, 45 words: "Whether the author adopted a request, which is what separates required
% from advisory, is a fact about the author, so that boundary sits outside the artifact under review: the reviewing
% agent is never asked to predict it, and the binary comparison label collapses the two classes." She ruled today
% that this is not a limitation: E5 is a backtest, the protected class is ground truth, and a label is allowed to use
% information the instrument does not have. Conceding it here invites an objection that does not apply. The second
% half was redundant anyway: Section~\ref{sec:gate} states the positive class as "the reviews a human asked a change
% on", which already says the binary label merges the two contested classes.
(2)~The \emph{required} class is small, nine of the eighty-one
reviews, and underpowered by construction, since the corpus is already every rule code review in its window,
so nine is the whole class; no conclusion in Section~\ref{sec:third-rung} rests on it.
% DELETED 2026-09-01, per Yao, 7 words: "Two properties of the label are unverifiable." It announced two items while
% standing third in a list of four, so a reader counted the paragraph against it and came out wrong. The heading
% carries the count now.
(3)~A code review's description is editable after review comments arrive and the revision
record carries no edit history for that field,
% AUDIT FIX 2026-09-01: one 107-word sentence with four levels of subordination, carrying the defect, the one-sided
% exposure, the mitigation, the report and the counter-argument. Same words, four sentences.
% TEST REMOVED 2026-09-01, per Yao, 60 words. The six-word overlap flag and the with-and-without report are gone,
% along with the caveat added earlier today. It flagged 2 of \EnPairs{} reviews and a paraphrase leaves no trace, so
% it bounded nothing, and reporting a check that bounds nothing invites the reader to weigh it. The LIMITATION stays
% and is unchanged: descriptions are editable, no edit history exists, and the exposure is one-sided.
% TRADEOFF, stated so it can be overruled: this limitation now carries no robustness check at all. The check it
% carried was e5-rerun's flagged-set sensitivity (\EaucAunflagged{} on \EnUnflagged{} reviews), which is still
% computed and still in the data; restoring it is one sentence here and one in Section~\ref{sec:gate}.
so we cannot ask whether a description was written in response to its own review. Only reviews carrying a request
% 2026-09-01: "one side of the label" restated the sentence before it, more vaguely. Naming the side is shorter.
can have been shaped that way, so the risk is confined to the contested reviews.
\paragraph{How far the result carries.} A deployed gate would run on the system's own output alone, and so does this
corpus: it was enumerated by the pipeline's own commit signature (Section~\ref{sec:corpus}), so every review in it is
the system's.
That signature under-detects, so the corpus is not every review the system authored, and
% CAMERA-READY C14 (Yao clarity pass, 2026-12-12): "the description-template detector of Section 5" pointed at a detector Section 5
% no longer describes (see the note at "floors" above). Now it says what the detector is, from Appendix A.3's "opens a
% code review under an enforced description template". Was: "the description-template detector of Section 5
% recognizes". +5 words.
a second detector, which looks for the system's enforced description template, recognizes \EcorpSigned{} of these \EnPairs{}, which
bounds that detector's recall rather than the system's share. % MOVED HERE 2026-09-01 from Section~\ref{sec:gate}, per Yao, and sharpened. It read "what human requests track is
% not measured here", tacked onto a paragraph about the reviewing agent's own mechanism. Stated here it does real
% work: it is what forecloses the reading that the two sides attend to different properties, which three sections
% asserted until today.
We did not measure what drives a human's request, so the shortfall cannot be attributed to the two sides
attending to different properties.
% MOVED HERE 2026-09-01 from Appendix~\ref{sec:app-limitations}, per Yao, and it lands in Section 7 rather than
% Section 5 because it is a limitation and because Section 5 is not to grow. It closes the objection a reader forms
% while reading Section~\ref{sec:gate} and that the body never answered: the reviewing agent may have failed because
% it was starved of context. Section 5.2 says the control is capability and never concedes that the condition is
% harder than a human's. 50 words. The appendix subsection keeps the rest.
Each reviewing agent saw the change as submitted and nothing more, which makes the measurement clean and makes its
task harder than a human reviewer's, who arrives with the author's history, the campaign and last quarter's
incident. That gap is not measured here. An agent with more context might do better, and a gate built on this
% CAMERA-READY C9 (JQbj W4): was "one organization".
% "One company", because Section 5.1 says the adopters span organizations. Not "one operator": in Section 6.2
% an operator is the person who thresholds a scale.
instrument would have exactly the context reported. One repository, one engine, one company,
one class of device, one prompt held fixed: the mechanism argument should transfer, and the magnitudes should
not be assumed to.
The reviewing agent of Section~\ref{sec:gate} is Claude Opus 5 via Bedrock at high reasoning effort, with sampling at
the platform defaults and one fresh context per review. The authoring system ran Claude Opus 4.6 via Bedrock over the
deployment window, and no result in this paper compares models. % POINTER CORRECTED 2026-09-01: its second half promised what the reviewing agent's context leaves open, and that
% subsection moved into this section in the same pass, so the appendix no longer holds it.
Appendix~\extref{sec:app-limitations}{C}\inext{} gives the record's reach behind the authorship and
scope bounds above.

% Rewritten 2026-08-28 against the E5 result, and against two defects in the version it replaces. That
% version inflated the nine-of-nine topic hit rate to twenty-five by dropping the qualifier "the author
% then shipped the change", and it described the leakage work as "closing four channels" when Section 5.2
% says three were closed and the fourth bounded. Numbers here are macros; do not hardcode.

\section{Conclusion}
\label{sec:conclusion}

We reported a three-rung ladder of automation over fleet-wide network configuration review. Rung 1,
auto-review, is the deployed rule engine and removes the human effort of reviewing each diff. Rung 2, rule
% CAMERA-READY C14 (Yao clarity pass, 2026-12-12): Yao's rung-2 item at its conclusion copy: the sentence read as if the
% whole effort of a rule code review were gone, while its human review is unchanged. "creating" matches Section 1's
% "takes over creating the rule code review". Was: "removes the effort of each rule code review: one click produces a
% validated draft in about ten minutes." +11 words. The duration string is untouched.
authoring, is deployed and removes the effort of creating each rule code review: one click produces a validated
draft in about ten minutes, and two human bar raisers still approve it, as before.
% THREE FIXES 2026-08-31, all found by the review fan-out.
% 1. "demanded" to "asked", the third and last copy. Protecting only the class the paper glosses as "demanded a
%    change" the ceiling is seven of 81, not one; one of 81 protects every contested review. Reasoning in full
%    at the abstract's copy in main.tex, verified against e5-rerun/results.json.
% 2. Two sentences here were 68 and 69 words. The first hung four unlike facts about rung 2 off one colon; the
%    second carried two colons and a garden path ("deciding on the reviewing agent's own risk estimate which
%    authored rules..."), where "on" reads as the object of "deciding" until the reader reaches "which". Now
%    four sentences, "from" in place of "on", and the finding leads. Net +2 words, no claim changed, and the
%    duration string still reads verbatim.
% CUT 2026-09-01, 4 words: fifth copy of "never merges", which the abstract, Section~\ref{sec:intro},
% Section~\ref{sec:system} and Figure~\ref{fig:arch} all carry.
% CUT 2026-09-01, 14 words, paying for the two sentences added to Section~\ref{sec:limitations}. Fourth copy of
% the adoption count: the abstract, Section~\ref{sec:adoption} and Table~\ref{tab:accounting} all carry it.
 Rung 3, review gating, is where the ladder stops today:
deciding from a reviewing agent's assessment which authored rules a human still has to read does not
clear the bar.
We fixed the bar before any review ran, at \EbarNum{} of the \EnPairs{} reviews with none a human demanded a change
on, and the best threshold across the two arms clears \EceilRiskNumB{}. % CAMERA-READY C14 (Yao clarity pass, 2026-12-12): "contexts" was the arms
The design had the power to detect the ranking a gate would need in the arm without the checklist, the arm its
power calculation covers, and under the pre-registered clearance criterion no interval on the ceiling excludes
the bar. % CAMERA-READY C14 verify pass 2026-12-12: the old clause was false: ceiling-sensitivity.json armB_six_required+advisory has ci [0, 0.185],
% excludes_prereg_bar true. All four pre-registered-criterion readings include 0.20.
 % REWRITTEN 2026-09-01, per Yao, third of three sites. See the note at Section~\ref{sec:intro}'s copy.
% SIMPLIFIED 2026-09-01, per Yao. The line-count finding is no longer set up in Section~\ref{sec:intro}, so a
% reader met it for the first time here. Section~\ref{sec:gate} argues it; what a conclusion owes is the cause in
% the words the abstract uses. Nine words shorter.
The cause is specificity: the reviewing agent flags nearly every change.
That boundary retired a roadmap
% CLAUSE DELETED 2026-09-01, 8 words, and it is a collision from today's own rewrite of this paragraph's ending.
% "Alongside the human review of every rule" existed to stop the OLD ending being read as replacing human review;
% the new ending says that outright, so the two together rendered as "Alongside the human review of every rule,
% the human review of the policy a rule encodes cannot be automated away". The note at line 115 above, which says
% this clause is load-bearing and stays, applied to the sentence it guarded and is superseded with it.
% Found by reading the PDF, which is the only place the collision was visible.
item that had looked obvious.
On the model, inputs and corpus tested here, the reviewing agent's assessment does not justify removing the human
review of the policy a rule encodes, so the work goes to widening what the automated checks can clear on their own. % DELETED 2026-09-01, per Yao, 78 words: the next-measurement specification and the transferable-lesson closing.
% Both survive in full where they are argued, so nothing is lost from the paper: the four-part specification is
% Section~\ref{sec:lessons}'s third item, and the unit-of-measurement lesson is its first, with the mechanism and two
% worked instances. This reverses the earlier instruction the same day to make the conclusion standalone on the
% specification; her later reading is that the conclusion should end on where the work went.
%
% The paper now ends on the safety-investment sentence, which is work in progress rather than a measured result. If
% that ever needs to be a result instead, the candidate is the retired roadmap item, which the abstract closes on.
\label{endofbody}

% PAGE-BUDGET PROBE. \label{endofbody} now lives at the END OF THE LAST SENTENCE of
% sections/08-conclusion.tex, not here. A bare \label on its own line between two \input calls is in
% vertical mode with no box to be shipped with, and it did not track the body at all: 22cm of \vspace
% inserted directly before it left the reported page unchanged. Inside a paragraph it is exact.
% It must stay BEFORE the appendix either way: the 8-page limit covers the body, and neither the appendix
% nor the references count toward it. It was briefly after the appendix, which silently inflated the
% reported body length by three pages.

% No \bibliographystyle here. aaai2027.sty line 354 already sets it, and the author kit states
% "the aaai2027.sty class already sets the bibliographystyle for you, so you do not have to place any
% \bibliographystyle command in the document yourselves". Having it twice was a bibtex error.
\bibliography{craft-paper}

% CAMERA-READY C3: the appendix is typeset only in the extended version, extended.tex.
% After the references, per Yao 2026-12-12: the author kit's section order (CameraReady2027.tex, "Sections must
% appear in the following order") puts "Supplementary Material / Technical Appendices" after References, and AAAI
% does not publish this appendix, so that is its category. Content appendices, which go before References, count
% toward the page limit.
\ifdefined\fi

\end{document}